\pdfoutput=1
\documentclass{article}

\PassOptionsToPackage{numbers,sort&compress}{natbib}
\usepackage[preprint]{icwm}

\usepackage[utf8]{inputenc}
\usepackage[T1]{fontenc}
\usepackage{url}
\usepackage{booktabs}
\usepackage{amsmath,amssymb,amsthm}
\usepackage{microtype}
\usepackage{graphicx}
\usepackage{xcolor}
\usepackage{colortbl}
\usepackage{multicol}
\usepackage{enumitem}
\usepackage{caption}
\DeclareCaptionFont{eight}{\fontsize{8}{9.5}\selectfont}
\definecolor{citecolor}{HTML}{0071BC}
\definecolor{linkcolor}{HTML}{0071BC}
\usepackage[pagebackref=false,breaklinks=true,colorlinks,citecolor=citecolor,linkcolor=linkcolor,urlcolor=citecolor,bookmarks=false]{hyperref}

\newtheorem{remark}{Remark}
\newcommand{\E}{\mathbb{E}}
\definecolor{ours}{HTML}{EFF5DD}
\newcommand{\up}{$\uparrow$}
\newcommand{\dn}{$\downarrow$}
\newcommand{\appcontentsline}[3][0em]{\noindent\hspace*{#1}\hyperref[#2]{\ref*{#2}\quad #3}\dotfill\pageref*{#2}\par}
\definecolor{held}{HTML}{2CA02C}
\definecolor{failed}{HTML}{D62728}
\definecolor{partly}{HTML}{7F7F7F}

\newcommand{\pred}[4]{\par\noindent\hangindent=0.8em\hangafter=1\rightskip=1.3em plus 1fil\relax
  #1: #2 $\rightarrow$ #3\unskip\nobreak\hfill\rlap{\hbox to 1.3em{\hfil #4}}\par}

\title{Fine-Tuning World Models Without Losing\\ Their Sense of External Forces}

\author{%
  Niraj Pudasaini \qquad Nikolaus Correll \\
  University of Notre Dame \\
  \texttt{npudasai@nd.edu}
}

\begin{document}

\maketitle

\begin{abstract}
World models give gradients for training controllers and learn from a robot's logs what is hard to model by hand, such as wear. Unlike the equations of an analytical model, a world model has no input for an outside force, yet a robot that is led by the hand or carries a load must sense such forces. When such forces act but are not recorded, fine-tuning teaches the model that the pulled motion is the robot's own, a bias that system identification avoids by measuring the force. We measure what this costs a world model by replaying each simulated step without the force. After fine-tuning on walks during which the hand was tugged and the tugs were not recorded, the model of a simulated Unitree G1 humanoid detects 2\% of 20\,N tugs. Fine-tuned on walks without tugs, it detects 98\%. Its prediction error improves in both cases, so the usual check does not show the loss. Tugs in only 2\% of the walks do nearly the same, and a wheeled quadruped's model responds half as strongly. The loss matches what the robot's state and recorded motor commands reveal about the force. To keep the sensing without a force sensor, we give the original model's own force estimate to fine-tuning as an extra input that is set to zero in use. The model then detects 100\% of the tugs, also on a G1 with simulated joint wear, where hiding the force leaves 14\%, and a person who leads it by the hand needs less pull than with a classical momentum observer. Carrying and pushing remain to be tested.
\end{abstract}

\begin{figure}[h]
\centering
\includegraphics[width=\textwidth]{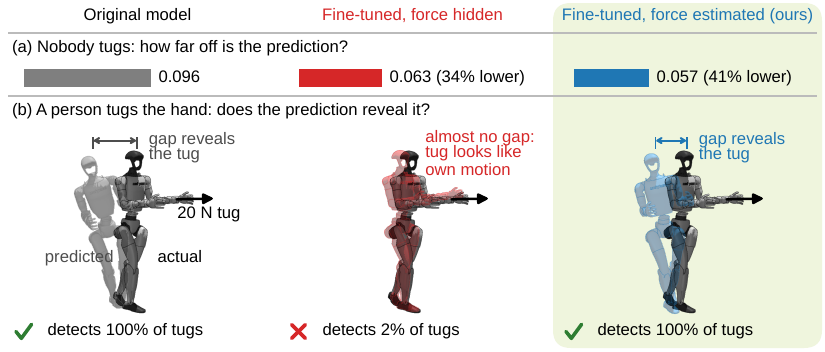}
\caption{\textbf{Fine-tuning with the force hidden improves the prediction but loses the tug; with the force as an input it keeps both.}
(a)~One-step prediction error of a simulated Unitree G1, walking undisturbed. (b)~Solid: the robot 0.64\,s into a 20\,N tug at the hand. Color: each model's prediction from the start of the tug for the same motor commands. After fine-tuning with the tug hidden, the prediction includes the tug's effect. Our model receives the tug, estimated by the original model, as an input in fine-tuning. Numbers: Table~\ref{tab:main}.}
\label{fig:teaser}
\end{figure}

\section{Introduction}\label{sec:intro}

World models are used for planning and policy learning \citep{ha2018world,hafner2025mastering}, also on physical robots \citep{wu2023daydreamer} and humanoids \citep{liao2026supermimic}. The one we use \citep{supermimic_mjlab} is a neural network that predicts the next state from the current state and action. It provides gradients for training a controller, and on a GPU its rollouts can be more than ten times faster than those of a physics simulator \citep{liao2026supermimic}. Fine-tuned on the robot's logs, it can also learn what is hard to model by hand, such as worn joints, weaker motors or a slippery floor \citep{chen2026humanoidndm}.

An analytical model, such as the rigid-body simulator MuJoCo \citep{todorov2012mujoco}, has the opposite strengths. An outside force is a separate term in its equations, so the difference between the predicted and the measured motion gives the force \citep{deluca2006collision,haddadin2017collisions}. This holds only as long as the model matches the robot. Friction that is not modeled appears as a force, and joint friction and damping, the wear we simulate, are hard to identify \citep{chen2026wmsysid}. Such models can also be differentiated, but contact makes their gradients discontinuous or requires a softer, less accurate contact model \citep{schwarke2024learning}.

A humanoid that works with people needs both strengths. When it carries a box or pushes a cart, it has to predict its motion under the load, and a pull at its hand can show where a person wants it to go. A robot that does not notice the pull keeps walking against the person, and one that mistakes the pull for a load recoils when the person lets go \citep{gu2026physself}.

An accurate world model also reveals a force through its prediction error \citep{domberg2025anomaly}, but it can lose this ability when it learns from logs. Fine-tuning by prediction error fits the average next state. Once a force has moved the robot, this average contains the force's continued effect, so the model predicts the pushed motion as the robot's own and no longer senses the force (Figure~\ref{fig:teaser}). In system identification, it is common practice to avoid this by identifying the robot in free motion or by measuring the disturbance \citep{ljung1999system}. World models are often fine-tuned without this step. DayDreamer keeps learning while the robot is pushed \citep{wu2023daydreamer}, and HumanoidNDM learns the pull of elastic bands together with the dynamics of a humanoid \citep{chen2026humanoidndm}.

This failure is easy to overlook, because validation by prediction error favors the biased model
\citep{lambert2020objective}. A model that has absorbed the forces predicts the logs better than the original model,
and can even predict them better than the exact force-free physics. The underlying statistics are well known from system identification and reinforcement learning (RL) with hidden confounders, where an unmodeled disturbance biases the fitted model
\citep{forssell1999closed,rezende2020causally}. When a rigid-body model adapts online, its estimate of an external torque is known to return to zero soon after the peak \citep{birjandi2020model}. To our knowledge, it has not been measured how much force sensing a world model loses in this way, which signals cause the loss, and how to avoid it.

We study these questions for external forces on a simulated Unitree G1 humanoid, using a public reproduction of the
SuperMimic world model \citep{liao2026supermimic,supermimic_mjlab}. To keep the sensing, we combine the strengths of both kinds of model. The world model learns the robot, and the force enters fine-tuning as a separate term, as in an analytical model. This input is zero when we use the model as a sensor. A force map, from a rigid-body model or learned with the force input, then converts the prediction error into a force.
The input can be a measured force, but for hand tugs, which the original model already senses, the original model's own force estimate is enough, so no force sensor is needed. Fine-tuning cannot always be avoided: on a G1 with simulated joint wear, the original model's prediction error rises from 0.096 to 0.343.

We make three contributions:
\begin{itemize}[leftmargin=1.5em,itemsep=1pt,topsep=2pt,parsep=0pt]
\item \textbf{A blind spot in fine-tuning, and a way to measure it.} We replay each simulated step without the force, which gives the share of a force's effect that a model has learned to predict. After fine-tuning on walks with unrecorded hand tugs, a humanoid's model recovers 10\% of a sustained 20\,N tug instead of 98\% and detects 2\% of the tugs instead of 98\%. A quadruped's model loses about half. Tugs in 2\% of the walks are enough, and the prediction error improves (0.096 to 0.063), so the usual validation does not show the loss.
\item \textbf{Its cause.} A model can learn a force only from the signals that reveal it. A sustained force shows in the robot's state, and the loss matches the share of the force that the state predicts. A brief force also shows in the controller's reaction, and the recorded actions explain a third to a half of its loss.
\item \textbf{A remedy without a force sensor.} We give the force to fine-tuning as a separate input and set it to zero in use, so that the model attributes the pulled motion to the force and not to the robot. The original model's own force estimate is enough as this input. The model then predicts as well as with the force hidden (0.057 against 0.063) and detects 100\% of the tugs. On a G1 with simulated joint wear, where fine-tuning is needed, it detects 100\% against 14\%, and a simulated person leads the robot by the hand with 3.4\,N instead of 7.4\,N.
\end{itemize}

\begin{figure}[t]
\centering
\includegraphics[width=\textwidth]{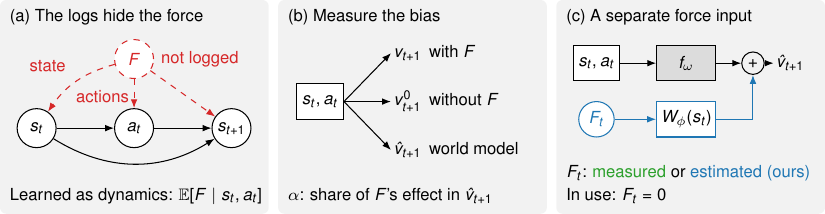}
\caption{\textbf{Problem and remedy.} (a) The force is not logged, but it changes the state and the controller's
actions, so a model fit by prediction error learns its expected effect (Eq.~\eqref{eq:mean}). (b) In simulation, we repeat each step without the force and measure how much of it a model has absorbed (Eq.~\eqref{eq:alpha}). As a sensor, the model gives a force estimate from its prediction error (Eq.~\eqref{eq:estimate}). (c) The remedy gives the force to fine-tuning as a
separate input (Eq.~\eqref{eq:forceinput}), measured or estimated by the original model, and sets it to zero in use.}
\label{fig:method}
\end{figure}

\section{Why fine-tuning absorbs forces}\label{sec:problem}

\paragraph{World model and force-free dynamics.}
We follow the notation of SuperMimic~\citep{liao2026supermimic}. The state $s_t$ holds the base pose, the joint
positions and the generalized velocity $v_t$ of base and joints. The action $a_t$ is a normalized joint setpoint, and
the context $\xi$ holds each episode's physical parameters. The world model $\hat s_{t+1} = f_\omega(\hat s_t, a_t, \xi)$ is a feedforward neural network that predicts how the state changes over one control step (Appendix~\ref{app:details}). It is fit on $k$-step windows from a buffer $\mathcal B$ of logged transitions, each rolled forward from a recorded state on the recorded actions:
\begin{equation}
\mathcal L(\omega) = \E_{\mathcal B}\Big[\sum_{j=1}^{k} \|\hat s_j - s_j\|^2_{N}\Big],
\label{eq:loss}
\end{equation}
where $\|\cdot\|_N$ scales each state group by a fixed factor (Appendix~\ref{app:details}). Let $F_t \in \mathbb{R}^2$
be a horizontal external force on body $b$ during step $t$. To sense this force, we need the velocity $v^0_{t+1}$ that
the robot would have reached from the same state, action and context without the force. To first order,
\begin{equation}
v_{t+1} \approx v^0_{t+1} + \Gamma_b(s_t)\, F_t, \label{eq:force}
\end{equation}
where the force map $\Gamma_b(s_t)$ of the rigid-body model gives the change of the velocity per unit force on body $b$
over one control step. In causal terms, $v^0_{t+1}$ is the next velocity under an intervention that removes the force
while the model's inputs keep their recorded values \citep{pearl2009causality}:
\begin{equation}
v^0_{t+1} = \E\big[v_{t+1} \mid s_t, a_t, \xi, \mathrm{do}(F_t = 0)\big].
\label{eq:target}
\end{equation}

\paragraph{What prediction error learns.}
A model fit by prediction error learns the average effect of any hidden force that its inputs predict.
In our buffers, a force lasts several steps and moves the robot, and the controller reacts to it, so the force is a common cause of the model's inputs and of the next state (Figure~\ref{fig:method}a). For $k = {}$1 and an
expressive model, the minimizer of~\eqref{eq:loss} then has the velocity part
\begin{equation}
\hat v_{t+1} = v^0_{t+1} + \Gamma_b(s_t)\, \bar F_t, \qquad \bar F_t = \E_{\mathcal B}[F_t \mid s_t, a_t, \xi].
\label{eq:mean}
\end{equation}
The expected force $\bar F_t$ is an omitted-variable bias that more data do not remove. It is the bias known from system identification with an unmeasured disturbance \citep{ljung1999system,forssell1999closed}. We split it by the information
that reveals the force,
\begin{equation}
\bar F_t = \underbrace{\E_{\mathcal B}[F_t \mid s_t, \xi]}_{\text{state}}
+ \underbrace{\E_{\mathcal B}[F_t \mid s_t, a_t, \xi] - \E_{\mathcal B}[F_t \mid s_t, \xi]}_{\text{action}}.
\label{eq:split}
\end{equation}
A force with zero mean given the inputs leaves no bias, and a constant force leaves a constant bias, which the
calibration of the force estimate~\eqref{eq:estimate} largely removes. For $k > {}$1 the recorded actions reveal
further forces. Inside a training window, they react to a force that has moved the true states, while the predicted
states do not contain that force. The actions thus reveal forces that the state input does not, including brief forces
that start inside the window. Eq.~\eqref{eq:mean} describes one step only, so for $k = {}$8 we measure the outcome in
Section~\ref{sec:determinants}.

\paragraph{Model selection by prediction error.}
Let $\delta_t = v_{t+1} - v^0_{t+1}$ be the effect of the force, $m_t = \E_{\mathcal B}[\delta_t \mid s_t, a_t, \xi]$
its expected value given the inputs, and $d_t = \hat v_{t+1} - v^0_{t+1}$ the deviation of a model's one-step
prediction from the force-free dynamics.
\begin{remark}\label{prop:selection}
For any model whose one-step prediction is a function of $(s_t, a_t, \xi)$, and any fixed weighting of the norm,
\begin{equation}
\E_{\mathcal B}\|\delta_t\|^2 - \E_{\mathcal B}\big\|v_{t+1} - \hat v_{t+1}\big\|^2
= \E_{\mathcal B}\|m_t\|^2 - \E_{\mathcal B}\|d_t - m_t\|^2. \label{eq:prop}
\end{equation}
\end{remark}
The left side is how much better a model predicts $\mathcal B$ than the exact force-free dynamics, and we derive the
identity in Appendix~\ref{app:analysis}. The model that predicts the logs best is the one that contains the expected
force, $d_t = m_t$, whereas the force-free dynamics have $d_t = 0$. Selecting or validating models by prediction error
on data with hidden forces therefore prefers the biased model.

\paragraph{Measures.}
We use three measures. In simulation, $(s_t, a_t, \xi)$ determine $v^0_{t+1}$, and we obtain it by repeating the step
without the force (Figure~\ref{fig:method}b). We define the \emph{absorption} as
\begin{equation}
\alpha = \frac{\sum_t d_t^\top \delta_t}{\sum_t \|\delta_t\|^2},
\label{eq:alpha}
\end{equation}
where the sums run over the steps of a known applied force. It measures how much of a removed force's effect the model
still predicts, about 0 for the force-free dynamics and 1 for a fully expected force. As a regression slope along
$\delta_t$ it can fall below 0 or exceed 1, so we compare it with the value of a model fine-tuned on undisturbed data.
To use a model as a sensor, we convert its one-step prediction error $e_t = v_{t+1} - \hat v_{t+1}$ into a force
estimate by weighted least squares,
\begin{equation}
\hat F_t = \arg\min_F\, \big\| e_t - \mu - \Gamma_b(s_t)\, F \big\|^2_{\Sigma^{-1}}, \label{eq:estimate}
\end{equation}
where $\mu$ and $\Sigma$ are the mean and covariance of $e_t$ on steps without external force. Under~\eqref{eq:mean}
the estimate recovers only $F_t - \bar F_t$. The \emph{sensitivity} $\kappa = \E[\hat F_t^\top F_t] / \E[\|F_t\|^2]$ is
the gain of the estimate along a known applied force, 1 when the full force is recovered and 0 when none is. Finally,
we count a force as \emph{detected} when the prediction error, whitened with $\mu$ and $\Sigma$, exceeds a threshold
(Section~\ref{sec:setup}). Absorption and detection do not use a force map, whereas $\kappa$ depends on $\Gamma_b$.

\section{A separate force input}\label{sec:method}

From the logs alone, the force-free dynamics cannot be separated from the expected force wherever the inputs predict it. Information about the force resolves this. We compare four ways of fine-tuning the
\emph{original model} $f_{\omega_0}$, the world model of a public, unofficial reproduction of
SuperMimic~\citep{supermimic_mjlab}, trained with randomized physics and without external forces. In all
four, we update every dynamics weight with~\eqref{eq:loss}, at $k = {}$8 unless stated, and they differ only in what they receive about the force.

We fine-tune the \emph{undisturbed model} on walking without external forces and the \emph{hidden-force model} on walking with forces of which it sees only the transitions. The \emph{measured-force model} receives the true
force as a separate input (Figure~\ref{fig:method}c), as a measured disturbance enters system
identification~\citep{ljung1999system}:
\begin{equation}
\hat s_{t+1} = f_\omega(\hat s_t, a_t, \xi) + \begin{bmatrix} 0 \\ W_\phi(\hat s_t)\, F_t \end{bmatrix}.
\label{eq:forceinput}
\end{equation}
The learned force map $W_\phi$ is a separate network that we train jointly with $f_\omega$. It gives the change of the next velocity per unit force. Since the force term can account for the force, $f_\omega$ does not need to absorb
it. In use, we set the input to zero (no external force), and the prediction error gives the force
estimate~\eqref{eq:estimate}. The measured-force model knows the true force and serves as a reference.

The \emph{estimated-force model}, which we propose, needs no force sensor. We replace $F_t$ by the original model's own
estimate $\hat F_t$ on the fine-tuning data, after calibrating that model on 100 undisturbed episodes (16 minutes). It
does need the body on which forces act, the rigid-body force map there, and an original model that detects forces at
that body, which holds for the hand but not the torso of our humanoid. Any other force estimate can serve as the input, and in Section~\ref{sec:shift} we also use that of a classical disturbance observer. A latent variable in place of the force would need no estimate at all, but it has no physical zero, so we cannot identify it with the force. We test it in Appendix~\ref{app:results}.

\section{Experimental setup}\label{sec:setup}

\paragraph{Robot and data.}
Unless stated otherwise, the robot is a simulated Unitree G1 humanoid with 29 actuated joints. We simulate it in
MuJoCo~\citep{todorov2012mujoco}, the simulator in which the original model was trained, with the joint position
controllers of mjlab~\citep{zakka2026mjlab} at a control step of 20\,ms. On a walking log of a real G1, the original model predicts the velocity over 160\,ms as accurately as MuJoCo (error 0.33 for both, Appendix~\ref{app:reallog}). The simulated robot walks with a learned
forward-velocity controller that generated none of the original model's training data. A fixed residual policy also corrects its actions in 70\% of the fine-tuning episodes but in no test. Each fine-tuning buffer holds
walking episodes of up to 10\,s with one speed command per episode. In the \emph{tug} buffers, we pull the left hand
with 10 to 50\,N for 0.2 to 1\,s in a random horizontal direction, in every episode or in only 10\% or 2\% of them. In the \emph{shove} buffer, we push the torso with 100 to 500\,N for 0.1\,s. Appendix~\ref{app:details}
describes the other buffers (hand pulses and a constant tether).

\paragraph{Implementation details.}
We fine-tune all weights of the original model's dynamics network, a multilayer perceptron with three hidden layers of 2048 units, with Adam at a learning rate of $10^{-4}$ for 3000 updates on batches of 2048 windows of $k = {}$8 steps. A run takes a median of 10 minutes on one laptop GPU (RTX 5080). The main comparisons use three seeds, where a seed sets the buffer's episodes, the held-out split and the batch order. Table~\ref{tab:settings} in Appendix~\ref{app:details} lists the settings.

\paragraph{Tests.}
We evaluate all models on the same 4096 test episodes with switching speed commands, sensor noise and one horizontal force of 5 to 60\,N for 1\,s on the left hand or the torso, or no force. We report the sensitivity for a 20\,N
force, 0.4 to 1.0\,s after its onset, and count a force as detected if, within 0.5\,s of onset, the whitened prediction
error averaged over 0.1\,s exceeds the 99th percentile of the same statistic on the force-free steps of calibration episodes that also contain forces. For the absorption, we run 800 further episodes with a 20\,N force or none, in which we copy the
simulator at every step after the controller acts and step the copy without the force. The prediction error is
the noise-free one-step root mean square error of the next velocity, per component, on the episodes without force,
and the rollout error is the same error over 32-step rollouts on recorded actions.

\paragraph{Worn robot and hand guidance.}
To obtain a robot that requires fine-tuning, we add to every actuated joint passive damping of 0.75 times its controller damping gain and 0.3\,N\,m of dry friction. On this \emph{worn robot} we collect new buffers, recalibrate every
model and repeat the tests, keeping the rigid-body force map of the nominal robot. In \emph{hand guidance}, a simulated person leads the walking robot by its left hand through four speed
changes. The person pulls on the hand with a spring-damper force, and the robot integrates its estimate of the forward
force into its speed command. We report the pull, that is, the force the person must apply, as a median over the same
48 trials.

\paragraph{Baselines and reporting.}
As a classical baseline, we run the momentum observer of ADAPT~\citep{lyu2026adapt}, which compares the robot's
measured momentum with the prediction of the nominal rigid-body model. We use it as released and in a fast setting
without its low-pass filter (Appendix~\ref{app:details}). As standard ways of retaining the original model, we
fine-tune with the force hidden under a weight anchor~\citep{li2018explicit}, with early stopping, or without the
steps that the original model flags as disturbed. Values $x \pm y$ are means and population standard deviations over three seeds.

\section{Results}\label{sec:results}

\begin{table}[t]
\centering\small
\caption{\textbf{Fine-tuning with hidden forces removes the sensitivity where the forces act, and a force
input keeps it.} Simulated G1, means over three seeds (original model: one). $\kappa$: gain of the force estimate along
a 20\,N force. $\alpha$: share of a removed 20\,N force's effect that the model still
predicts. Detected: share of 20\,N hand forces detected within 0.5\,s. No
model detects a 20\,N torso force. Error: one-step prediction error per velocity component on undisturbed walking. The last two rows use torso shoves.}
\label{tab:main}
\setlength{\tabcolsep}{5pt}
\begin{tabular}{@{}lcccccc@{}}
\toprule
 & \multicolumn{3}{c}{Hand force} & \multicolumn{2}{c}{Torso force} & \\
\cmidrule(lr){2-4}\cmidrule(lr){5-6}
World model & $\kappa$ \up & $\alpha$ \dn & Detected \up & $\kappa$ \up & $\alpha$ \dn & Error \dn \\
\midrule
Original model & 0.96 & $-$0.02 & 100\% & 0.78 & 0.14 & 0.096 \\
Undisturbed model & 0.98 & $-$0.06 & 98\% & 0.87 & 0.09 & 0.085 \\
Hidden-force model & 0.10 & 0.95 & 2\% & 0.77 & 0.10 & 0.063 \\
Measured-force model & 0.89 & 0.15 & 100\% & 0.88 & 0.11 & 0.056 \\
\rowcolor{ours}Estimated-force model (ours) & 0.83 & 0.19 & 100\% & 0.87 & 0.12 & 0.057 \\
\midrule
Hidden-force model, shoves & 1.07 & $-$0.22 & 100\% & 0.12 & 1.26 & 0.091 \\
Measured-force model, shoves & 0.93 & $-$0.01 & 100\% & 0.95 & 0.00 & 0.064 \\
\bottomrule
\end{tabular}
\end{table}

\subsection{Hidden forces become dynamics}\label{sec:q1}

Table~\ref{tab:main} shows that fine-tuning on hidden tugs removes the model's sensitivity at the hand. The
hidden-force model recovers 0.10\,$\pm$\,0.01 of a 20\,N hand force and detects it in 1 to 3\% of the episodes, whereas
the undisturbed model, which we fine-tune in the same way on walking without tugs, recovers 0.98 and detects 98\%.
Hidden shoves remove the torso sensitivity in the same way (0.12\,$\pm$\,0.01, compared with 0.87). In both cases the
sensitivity at the other body changes by at most 0.11, so the loss is limited to the body on which the hidden forces
acted.

\begin{figure}[t]
\centering
\includegraphics[width=\textwidth]{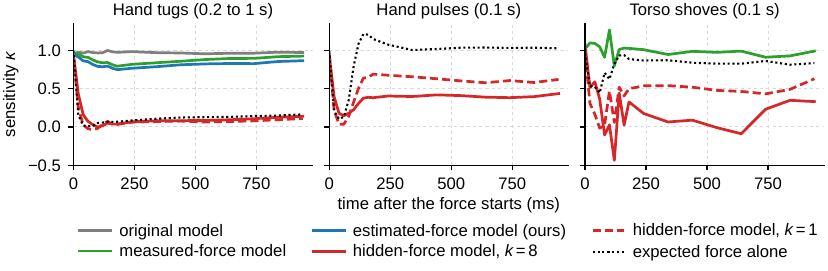}
\caption{\textbf{After a force starts, the hidden-force model senses it at first and then loses it.} Sensitivity
$\kappa$ after a 20\,N force starts, for models
fine-tuned on hand tugs, hand pulses and torso shoves. Dotted: what the expected force alone predicts. For tugs, the model loses the force within 60\,ms. For brief forces, the sensitivity
returns only in part, more for $k = {}$1 than for $k = {}$8.}
\label{fig:timecourse}
\end{figure}

We use the force-free replay to test whether this loss is in the learned dynamics or in the force readout. When we
remove a hand force in the simulator, the hidden-force model still predicts 0.95 of its effect, whereas the undisturbed
model predicts $-$0.06. Over 30 combinations of a model and the body at which its buffer had forces, the absorption
follows the lost sensitivity $1 - \kappa$ with a rank correlation of 0.93, so the loss is in the dynamics. At the first
step under a new force, every model still recovers 0.93 to 1.10 of it, but the hidden-force model then drops to 0.43,
0.16 and 0.07 within 60\,ms, as soon as the state reflects the force (Figure~\ref{fig:timecourse}).

The prediction error does not reveal this loss. On undisturbed walking, fine-tuning with hidden tugs lowers the error
from 0.096 for the original model to 0.063 (Table~\ref{tab:main}). The undisturbed model reaches 0.085, a weak reference for reasons we give in Section~\ref{sec:q2}. On a new tug buffer, the hidden-force models fine-tuned on tugs in every episode
predict better than the exact force-free simulator. This is possible by Remark~\ref{prop:selection} (Appendix~\ref{app:resq1}).

\begin{table}[t]
\begin{minipage}[t]{0.43\textwidth}
\centering\small
\captionof{table}{\textbf{Results on the second robot.} Go2-W, 40\,N body pull. With this robot's force estimate (mass times the error of the body's velocity), full sensing gives $\kappa \approx {}$1.22. Three seeds for the hidden-force model, one for the others.}
\label{tab:go2w}
\setlength{\tabcolsep}{4pt}
\begin{tabular}{@{}lccc@{}}
\toprule
World model & $\kappa$ & $\alpha$ & Error \\
\midrule
Original & 1.22 & 0.01 & 0.386 \\
Undisturbed & 1.21 & 0.02 & 0.236 \\
Hidden-force & 0.58 & 0.56 & 0.256 \\
Measured-force & 1.23 & 0.00 & 0.244 \\
\rowcolor{ours}Estimated-force (ours) & 1.22 & 0.01 & 0.245 \\
\bottomrule
\end{tabular}
\end{minipage}\hfill
\begin{minipage}[t]{0.55\textwidth}
\centering\small
\captionof{table}{\textbf{Measured and predicted sensitivity of hidden-force models.} G1. $\kappa$: sensitivity at the
body of the hidden force. Predicted: the $\kappa$ that the expected force alone predicts. $\alpha$: absorption.
Regenerated: actions recomputed inside each training window. Three seeds, except tugs at $k = {}$1 (one).}
\label{tab:leak}
\setlength{\tabcolsep}{4pt}
\begin{tabular}{@{}llccc@{}}
\toprule
Hidden force & Training & $\kappa$ & Predicted & $\alpha$ \\
\midrule
Tugs, every episode & $k = {}$8 & 0.10 & 0.14 & 0.95 \\
Tugs, 2\% of episodes & $k = {}$8 & 0.14 & 0.13 & 0.89 \\
Tugs, every episode & $k = {}$1 & 0.08 & 0.14 & 0.93 \\
Tugs, every episode & regenerated & 0.10 & 0.14 & 0.92 \\
\midrule
Shoves, 0.1\,s & $k = {}$8 & 0.12 & 0.83 & 1.26 \\
Shoves, 0.1\,s & $k = {}$1 & 0.48 & 0.83 & 0.42 \\
Shoves, 0.1\,s & regenerated & 0.42 & 0.83 & 0.51 \\
\bottomrule
\end{tabular}
\end{minipage}
\end{table}

We repeat the experiment on a simulated Unitree Go2-W, a 19\,kg quadruped with a wheel on each leg, with the world
model of an independent SuperMimic implementation~\citep{go2w_supermimic}. Hidden pulls on the body remove about half of the sensitivity (Table~\ref{tab:go2w}). The hidden-force model recovers 0.58\,$\pm$\,0.00 of a 40\,N pull,
compared with 1.21 for the undisturbed model, and absorbs 0.56\,$\pm$\,0.00, versus 0.02. The size of the loss follows from how much of the pull the model's inputs reveal. A regressor of the pull from those inputs, fit before any
fine-tuning, recovers 0.60 of it, so we expect 0.40 of the original model's sensitivity to remain and measure 0.47.
On the G1, the state reveals nearly all of a tug and nearly all sensitivity is lost. Networks trained from
scratch also lose a sustained tug once their data allow them to sense it (Appendix~\ref{app:results}), so the effect does not require a pretrained model.

\subsection{What reveals the force?}\label{sec:determinants}

We first ask which inputs reveal a sustained force. A regressor that we fit to predict the hidden tug force from the
state and the action reaches $R^2 = {}$0.93, and the sensitivity it predicts through~\eqref{eq:mean} is within 0.06 of
the measured one for every tug buffer (Table~\ref{tab:leak}). The state alone explains the same share, since adding
the action changes $R^2$ by at most 0.01 at one step. Sustained forces are thus revealed by the robot's state, and how
often the force occurs matters far less. With tugs in only 2\% of the episodes, which is 0.4 to 0.5\% of the
transitions, the model still loses the force ($\kappa = {}$0.14\,$\pm$\,0.02, $\alpha = {}$0.89\,$\pm$\,0.02) and
detects 1 to 18\% of 20\,N hand forces. Mixing undisturbed data into fine-tuning, as replaying earlier data would, does not remove the bias at these proportions.

Brief forces are revealed in part by the recorded actions. A model that contained only the expected force of a 0.1\,s
shove would sense a 1\,s test force after its first 0.1\,s, and the regressor predicts a sensitivity of 0.83 (Table~\ref{tab:leak}). However, the shove models recover 0.12 with $k = {}$8 and 0.48\,$\pm$\,0.02 with
one-step training, where no action reacts inside a window (Figure~\ref{fig:timecourse}). To remove this reaction at $k = {}$8, we recompute the actions from the model's predicted states inside each window. The torso sensitivity rises to 0.42\,$\pm$\,0.03 and the absorption falls from 1.26 to 0.51\,$\pm$\,0.02, while the tug
models, whose force the state already reveals, remain at 0.10\,$\pm$\,0.01. The recorded actions explain a third to a half of the loss.

\subsection{Keeping prediction and sensing}\label{sec:q2}

Table~\ref{tab:main} also shows that a force input keeps most of the sensitivity without a loss in prediction accuracy.
The measured-force and estimated-force models recover 0.89\,$\pm$\,0.00 and 0.83\,$\pm$\,0.02 of a hand force, detect
100\% of 20\,N hand forces, and have the lowest prediction error on undisturbed walking in the table (0.056 and 0.057).
The estimated force is a good substitute for the measured one because the original model's estimate recovers 1.00 of the true force
on the fine-tuning buffer. The undisturbed model also keeps the sensitivity, but its error is 1.5 times higher (0.085).
We attribute this to its buffer, which lacks the speed changes that the tugs cause, since an undisturbed buffer with
switching commands removes the difference on the worn robot (Section~\ref{sec:shift}).

Other ways of keeping the sensitivity reduce long-horizon accuracy. For the shove models, a shorter training horizon or
regenerated actions raise the sensitivity only together with the 32-step rollout error. Relative to $k = {}$8 on recorded actions, this error is 2.0 to 3.5 times larger with regenerated actions and 5.5 to 8.9 times for $k = {}$1. With a force input at $k = {}$8 on recorded actions, in contrast, the measured-force model recovers 0.95\,$\pm$\,0.01 at the torso with a rollout error of 0.100\,$\pm$\,0.006, versus 0.114\,$\pm$\,0.009 with the force hidden.  In hand guidance on the nominal
robot, the pull is 8.3\,N with the hidden-force model, versus 10.8\,N without force sensing and
2.9 to 3.1\,N with the force-input, original and undisturbed models.

\subsection{The worn robot}\label{sec:shift}

\begin{table}[t]
\centering\small
\caption{\textbf{On the worn robot, a force input keeps both the detection and the prediction error of fine-tuning.}
Measures as in Table~\ref{tab:main}, for hand forces. Pull: median over 48 guidance trials, read through each
model's own force map. Last row: the pull when
the robot is given the applied force, and without force sensing. Three seeds, except the original model.}
\label{tab:worn}
\setlength{\tabcolsep}{6pt}
\begin{tabular}{@{}lcccc@{}}
\toprule
World model & Error \dn & $\alpha$ \dn & Detected \up & Pull (N) \dn \\
\midrule
Original model & 0.343 & $-$0.26 & 90\% & 3.53 \\
Undisturbed model, switching commands & 0.115 & 0.15 & 96\% & 3.83 \\
Hidden-force model & 0.129 & 0.83 & 14\% & 7.41 \\
Measured-force model & 0.124 & 0.15 & 100\% & 3.12 \\
\rowcolor{ours}Estimated-force model (ours) & 0.125 & 0.10 & 100\% & 3.36 \\
\midrule
Applied force / no force sensing & & & & 2.77 / 7.73 \\
\bottomrule
\end{tabular}
\end{table}

On the worn robot, the model has to be fine-tuned to predict well, and hiding the force during fine-tuning again
removes the detection (Table~\ref{tab:worn}). The prediction error of the original model rises from 0.096 to 0.343 per
component. Its sensing, however, survives recalibration. It detects 90\% of 20\,N hand forces (100\% on the
nominal robot), and a person needs a pull of 3.53\,N, compared with 2.77\,N when the robot is given the applied force
itself. Fine-tuning on the worn robot's tug buffer reduces the error by a factor of 2.7 to 2.8. With the force hidden,
the model absorbs the force in all three seeds and detects 14\,$\pm$\,3\%, and the pull of 7.41\,$\pm$\,0.19\,N is
close to the 7.73\,N needed without force sensing. The two force-input models reach the same prediction error and
detect 100\%.

We also tested simpler alternatives. Keeping the original model as the sensor next to a copy fine-tuned with the force
hidden predicts nearly as well (0.129) and detects 90\% instead of 100\%, but it requires two models and has no learned
force map. A model fine-tuned on an undisturbed recording predicts as well only if the recording's speed commands switch as in the test (0.115), and it detects 95 to 98\%. No standard way of retaining the original model keeps the detection at this prediction error in our single runs. The strongest weight anchor detects 28\%, and dropping the steps that the original model flags detects 79\% at an error of 0.140 (Appendix~\ref{app:results}).

\begin{figure}[t]
\centering
\includegraphics[width=\textwidth]{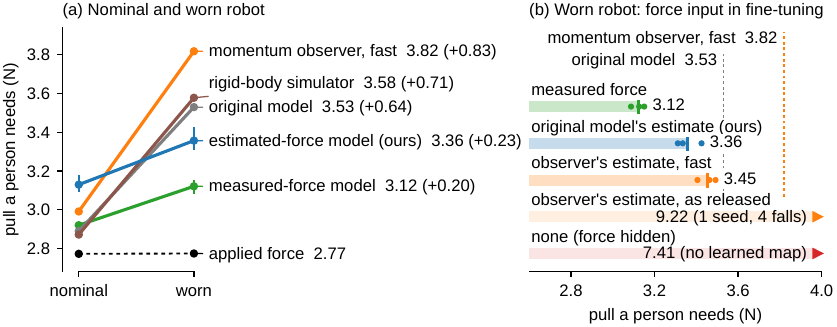}
\caption{\textbf{Hand guidance on the nominal and the worn robot.} Median pull over the same 48 trials; the applied force (2.77\,N) is the ideal. (a) On the worn robot, the momentum observer and the
original model need more pull, while the force-input models change little
(in parentheses: change from the nominal robot). (b) Worn robot: models fine-tuned with different force inputs; dots are seeds, dotted lines
the original model and the fast observer, and triangles mark values beyond the axis.}
\label{fig:adapt}
\end{figure}

In hand guidance, the force-input models need less pull because of the force map they learn. Joint friction
resists an external force, so the worn robot moves less per newton than the rigid-body force map assumes. Read through
that map, the force-input models recover 0.57 of a force and need 4.16 and 4.30\,N, more than the original model. Read through their learned maps, they recover 0.98 and 0.99 and need 3.12\,$\pm$\,0.03 and
3.36\,$\pm$\,0.06\,N. The learned force map, and not the better prediction, lowers the pull (Figure~\ref{fig:adapt}).

The momentum observer estimates a sustained force accurately on the nominal robot, but it reacts late. In its fast
setting, it recovers 1.00 of a sustained force but only 0.24 at the first step, where the original model recovers 0.95.
On the worn robot, joint friction and damping enter its residual together with the force. Its force error grows by a factor of 2.6 and its pull rises by 0.83\,N, compared with 0.20 and 0.23\,N for the force-input models
(Figure~\ref{fig:adapt}a). The observer's estimate can also serve as the force input, and the fine-tuned model then keeps the sensitivity and needs 3.45\,$\pm$\,0.04\,N.

\section{Related work}\label{sec:related}

\paragraph{Fine-tuning world models on operation data.}
A rise in prediction error can trigger fine-tuning
that adapts the model to a lasting change \citep{domberg2026selfadapting}. Concurrent work instead fits the physical parameters that the world model takes as inputs \citep{chen2026wmsysid}. Low prediction error can hide a wrong response to actions \citep{gaggar2026consequences}. Two recent methods protect the update from temporary disturbances, with fast and slow adaptation \citep{zhang2026epsilonwm} or by giving less weight to unpredictable responses \citep{zhang2026online}, but a long pull is neither brief nor unpredictable from the state. Others separate changes of the robot from outside forces with an analytical model \citep{gu2026physself}, but do not fine-tune on such logs.

\paragraph{Force sensing from prediction residuals.}
ADAPT and FAME feed the estimates of analytical models to humanoid policies \citep{lyu2026adapt,pudasaini2026fame}.  Learned estimators need force labels or data without contact \citep{lim2023proprioceptive}. The prediction errors of learned
forward models and world models also reveal forces and anomalies \citep{klintefors2026temporal,domberg2025anomaly}. We study what fine-tuning does to such a sensor (Table~\ref{tab:related} in Appendix~\ref{app:related}).

\paragraph{Confounding in learned dynamics.}
In closed-loop identification, feedback correlates the input with the disturbance. Prediction-error methods remain
consistent when the predictable part of the disturbance enters a separate noise model or a measured disturbance enters
as an input \citep{forssell1999closed,ljung1999system}, and instrumental variables restore consistency for neural
networks \citep{kon2022closed}. In RL, a model learns observational dynamics if the actions were chosen with information it does not see \citep{rezende2020causally,venkatesh2025confounding}. In force sensing, the part of the force that the state alone reveals also biases the model.

\section{Discussion and limitations}\label{sec:discussion}

A world model fit by prediction error on logs with unrecorded forces remains sensitive only to the part of a force that its inputs cannot predict. We recommend testing with applied forces and, in simulation, with the force-free replay.

A separate force input keeps prediction and sensing in one model. The estimated force requires undisturbed episodes for calibration and an original model that detects forces at the body where they act, unlike SuperMimic's at the G1's torso. We suggest logging a force estimate with the data and fine-tuning with it as an input.

These results bear on safety, because a controller that relies on a model fine-tuned with hidden forces hardly responds to a person's steady pull. With the expected load as the force input, the remaining difference could reveal a person's pull while the robot carries or pushes, but we have not tested this use. Since our models also miss weak forces, they do not replace a safety-rated sensor.

An accurate analytical model is the simpler force sensor. In hand guidance, the person needs 2.9\,N with a rigid-body simulator and 3.1\,N with our model. On the worn robot, our model does better (3.36 against 3.58\,N), but we did not refit the simulator, whose friction and damping can represent the wear we simulate.

All forces are simulated, on two robots with one controller and one pretrained, deterministic SuperMimic-type model each, with forces on known bodies and one kind of wear, and several side conditions are single runs. Sensing real forces is untested. We show the remedy only for models that predict from the current state. A Dreamer-style latent model does not sense a sustained force in any variant we trained (one seed, Appendix~\ref{app:results}). We did not test planning with the fine-tuned models.

\bibliographystyle{plainnat}
\bibliography{refs}

\begin{thebibliography}{34}
\providecommand{\natexlab}[1]{#1}
\providecommand{\url}[1]{\texttt{#1}}
\expandafter\ifx\csname urlstyle\endcsname\relax
  \providecommand{\doi}[1]{doi: #1}\else
  \providecommand{\doi}{doi: \begingroup \urlstyle{rm}\Url}\fi

\bibitem[Baradaran~Birjandi and Haddadin(2020)]{birjandi2020model}
Seyed~Ali Baradaran~Birjandi and Sami Haddadin.
\newblock Model-adaptive high-speed collision detection for serial-chain robot
  manipulators.
\newblock \emph{IEEE Robotics and Automation Letters}, 2020.

\bibitem[Chen et~al.(2026{\natexlab{a}})Chen, Wang, Wang, Feng, Lyu, Yi, and
  Wang]{chen2026humanoidndm}
Chao Chen, Zhenrong Wang, Jilong Wang, Yusen Feng, Jiangran Lyu, Li~Yi, and
  He~Wang.
\newblock {HumanoidNDM}: Closing the training-deployment gap of motion tracking
  via humanoid neural dynamics model.
\newblock \emph{arXiv preprint arXiv:2610.34126}, 2026{\natexlab{a}}.

\bibitem[Chen et~al.(2026{\natexlab{b}})Chen, Pastore, Roncone, and
  Schwager]{chen2026wmsysid}
Wenxi Chen, Vittorio Pastore, Alessandro Roncone, and Mac Schwager.
\newblock World-model-based system identification and adaptive humanoid
  control.
\newblock \emph{arXiv preprint arXiv:2612.25700}, 2026{\natexlab{b}}.

\bibitem[De~Luca et~al.(2006)De~Luca, Albu-Sch{\"a}ffer, Haddadin, and
  Hirzinger]{deluca2006collision}
Alessandro De~Luca, Alin Albu-Sch{\"a}ffer, Sami Haddadin, and Gerd Hirzinger.
\newblock Collision detection and safe reaction with the {DLR-III} lightweight
  manipulator arm.
\newblock In \emph{IROS}, 2006.

\bibitem[Domberg and Schildbach(2025)]{domberg2025anomaly}
Fabian Domberg and Georg Schildbach.
\newblock World models for anomaly detection during model-based reinforcement
  learning inference.
\newblock In \emph{IROS}, 2025.

\bibitem[Domberg and Schildbach(2026)]{domberg2026selfadapting}
Fabian Domberg and Georg Schildbach.
\newblock Self-adapting robotic agents through online continual reinforcement
  learning with world model feedback.
\newblock \emph{arXiv preprint arXiv:2603.04029}, 2026.

\bibitem[Forssell and Ljung(1999)]{forssell1999closed}
Urban Forssell and Lennart Ljung.
\newblock Closed-loop identification revisited.
\newblock \emph{Automatica}, 1999.

\bibitem[Gaggar et~al.(2026)Gaggar, Berry, and Murphey]{gaggar2026consequences}
Ayush Gaggar, Jared Berry, and Todd~D. Murphey.
\newblock Does your world model know actions have consequences?
\newblock \emph{arXiv preprint arXiv:2611.15048}, 2026.

\bibitem[Gu and Yan(2026)]{gu2026physself}
Qibin Gu and Yunfeng Yan.
\newblock {PhysSelf}: Robots recursively refine their physical self-knowledge
  through self--world reasoning.
\newblock \emph{arXiv preprint arXiv:2612.14455}, 2026.

\bibitem[Ha and Schmidhuber(2018)]{ha2018world}
David Ha and J{\"u}rgen Schmidhuber.
\newblock World models.
\newblock \emph{arXiv preprint arXiv:1803.10122}, 2018.

\bibitem[Haddadin et~al.(2017)Haddadin, De~Luca, and
  Albu-Sch{\"a}ffer]{haddadin2017collisions}
Sami Haddadin, Alessandro De~Luca, and Alin Albu-Sch{\"a}ffer.
\newblock Robot collisions: A survey on detection, isolation, and
  identification.
\newblock \emph{IEEE Transactions on Robotics}, 2017.

\bibitem[Hafner et~al.(2025)Hafner, Pasukonis, Ba, and
  Lillicrap]{hafner2025mastering}
Danijar Hafner, Jurgis Pasukonis, Jimmy Ba, and Timothy Lillicrap.
\newblock Mastering diverse control tasks through world models.
\newblock \emph{Nature}, 2025.

\bibitem[Klintefors et~al.(2026)Klintefors, Johansson, and
  Balkenius]{klintefors2026temporal}
Pierre Klintefors, Birger Johansson, and Christian Balkenius.
\newblock Temporal signatures of prediction error reveal external forces on an
  embodied robot.
\newblock \emph{Frontiers in Neurorobotics}, 2026.

\bibitem[Kon et~al.(2022)Kon, Heertjes, and Oomen]{kon2022closed}
Johan Kon, Marcel Heertjes, and Tom Oomen.
\newblock Neural network training using closed-loop data: Hazards and an
  instrumental variable ({IVNN}) solution.
\newblock \emph{IFAC-PapersOnLine}, 2022.

\bibitem[Lambert et~al.(2020)Lambert, Amos, Yadan, and
  Calandra]{lambert2020objective}
Nathan Lambert, Brandon Amos, Omry Yadan, and Roberto Calandra.
\newblock Objective mismatch in model-based reinforcement learning.
\newblock In \emph{L4DC}, 2020.

\bibitem[Li et~al.(2018)Li, Grandvalet, and Davoine]{li2018explicit}
Xuhong Li, Yves Grandvalet, and Franck Davoine.
\newblock Explicit inductive bias for transfer learning with convolutional
  networks.
\newblock In \emph{ICML}, 2018.

\bibitem[Liao(2025)]{liao2025beyondmimicdata}
Qiayuan Liao.
\newblock Dataset -- {BeyondMimic}: From motion tracking to versatile humanoid
  control via guided diffusion.
\newblock Zenodo, \url{https://doi.org/10.5281/zenodo.17529720}, 2025.

\bibitem[Liao et~al.(2026{\natexlab{a}})Liao, Shao, Long, Zakka, Horowitz,
  Abbeel, and Sreenath]{liao2026supermimic}
Qiayuan Liao, Yiyang Shao, Junfeng Long, Kevin Zakka, Roberto Horowitz, Pieter
  Abbeel, and Koushil Sreenath.
\newblock {SuperMimic}: Scaling humanoid whole-body control with one
  differentiable world model.
\newblock In \emph{CoRL}, 2026{\natexlab{a}}.

\bibitem[Liao et~al.(2026{\natexlab{b}})Liao, Truong, Huang, Gao, Tevet,
  Sreenath, and Liu]{liao2026beyondmimic}
Qiayuan Liao, Takara~E. Truong, Xiaoyu Huang, Yuman Gao, Guy Tevet, Koushil
  Sreenath, and C.~Karen Liu.
\newblock {BeyondMimic}: From motion tracking to versatile humanoid control via
  guided diffusion.
\newblock \emph{Science Robotics}, 11\penalty0 (117):\penalty0 eadx8924,
  2026{\natexlab{b}}.

\bibitem[Lim et~al.(2023)Lim, Kim, Cha, Kim, and Park]{lim2023proprioceptive}
Daegyu Lim, Myeong-Ju Kim, Junhyeok Cha, Donghyeon Kim, and Jaeheung Park.
\newblock Proprioceptive external torque learning for floating base robot and
  its applications to humanoid locomotion.
\newblock In \emph{IROS}, 2023.

\bibitem[Ljung(1999)]{ljung1999system}
Lennart Ljung.
\newblock \emph{System Identification: Theory for the User}.
\newblock Prentice Hall PTR, 2 edition, 1999.

\bibitem[Lyu et~al.(2026)Lyu, Jia, Zuo, Lu, Han, Li, Ma, Li, Li, and
  Yang]{lyu2026adapt}
Bofan Lyu, Jindou Jia, Kuangji Zuo, Yanshuo Lu, Shijia Han, Gen Li, Boyu Ma,
  Jingliang Li, Geng Li, and Jianfei Yang.
\newblock {ADAPT}: Analytical disturbance-aware policy training for humanoid
  locomotion.
\newblock In \emph{CoRL}, 2026.

\bibitem[Pearl(2009)]{pearl2009causality}
Judea Pearl.
\newblock \emph{Causality: Models, Reasoning, and Inference}.
\newblock Cambridge University Press, 2 edition, 2009.

\bibitem[Pudasaini et~al.(2026)Pudasaini, Zhang, Lavering, Conway, Roncone, and
  Correll]{pudasaini2026fame}
Niraj Pudasaini, Yutong Zhang, Jensen Lavering, Max Conway, Alessandro Roncone,
  and Nikolaus Correll.
\newblock {FAME}: Force-adaptive {RL} for expanding the manipulation envelope
  of a full-scale humanoid.
\newblock \emph{arXiv preprint arXiv:2603.08961}, 2026.

\bibitem[Rezende et~al.(2020)Rezende, Danihelka, Papamakarios, Ke, Jiang,
  Weber, Gregor, Merzic, Viola, Wang, Mitrovic, Besse, Antonoglou, and
  Buesing]{rezende2020causally}
Danilo~J. Rezende, Ivo Danihelka, George Papamakarios, Nan~Rosemary Ke, Ray
  Jiang, Theophane Weber, Karol Gregor, Hamza Merzic, Fabio Viola, Jane Wang,
  Jovana Mitrovic, Frederic Besse, Ioannis Antonoglou, and Lars Buesing.
\newblock Causally correct partial models for reinforcement learning.
\newblock \emph{arXiv preprint arXiv:2002.02836}, 2020.

\bibitem[Schwarke et~al.(2024)Schwarke, Klemm, Bagajo, Sleiman, Georgiev,
  Tordesillas, and Hutter]{schwarke2024learning}
Clemens Schwarke, Victor Klemm, Joshua Bagajo, Jean-Pierre Sleiman, Ignat
  Georgiev, Jesus Tordesillas, and Marco Hutter.
\newblock {Learning Deployable Locomotion Control via Differentiable
  Simulation}, 2024.

\bibitem[Todorov et~al.(2012)Todorov, Erez, and Tassa]{todorov2012mujoco}
Emanuel Todorov, Tom Erez, and Yuval Tassa.
\newblock {MuJoCo}: A physics engine for model-based control.
\newblock In \emph{IROS}, 2012.

\bibitem[{uwvwko-zzz}(2026)]{go2w_supermimic}
{uwvwko-zzz}.
\newblock {Go2W SuperMimic}: world-model policy learning for the {Unitree
  Go2-W} in mjlab.
\newblock \url{https://github.com/uwvwko-zzz/go2w-supermimic}, 2026.
\newblock Commit d4b5c8a, checkpoint go2w\_terrain\_v7\_40000; builds on
  Go2-SuperMimic, \url{https://github.com/Zhengtianjin/go2-supermimic}.

\bibitem[Venkatesh and Malikopoulos(2025)]{venkatesh2025confounding}
Nishanth Venkatesh and Andreas~A. Malikopoulos.
\newblock Model-based reinforcement learning under confounding.
\newblock \emph{arXiv preprint arXiv:2512.07528}, 2025.

\bibitem[Wei(2026)]{supermimic_mjlab}
Rongfeng Wei.
\newblock {SuperMimic Mjlab}: an unofficial reproduction of {SuperMimic} in
  mjlab.
\newblock \url{https://github.com/Breezewrf/supermimic_mjlab}, 2026.
\newblock Commit a7cee74, includes the trained world-model checkpoint.

\bibitem[Wu et~al.(2023)Wu, Escontrela, Hafner, Abbeel, and
  Goldberg]{wu2023daydreamer}
Philipp Wu, Alejandro Escontrela, Danijar Hafner, Pieter Abbeel, and Ken
  Goldberg.
\newblock {DayDreamer}: World models for physical robot learning.
\newblock In \emph{CoRL}, 2023.

\bibitem[Zakka et~al.(2026)Zakka, Liao, Yi, Le~Lay, Sreenath, and
  Abbeel]{zakka2026mjlab}
Kevin Zakka, Qiayuan Liao, Brent Yi, Louis Le~Lay, Koushil Sreenath, and Pieter
  Abbeel.
\newblock mjlab: A lightweight framework for {GPU}-accelerated robot learning.
\newblock \emph{arXiv preprint arXiv:2601.22074}, 2026.

\bibitem[Zhang et~al.(2026{\natexlab{a}})Zhang, Zhang, Ren, Bin, Zhu, and
  Shen]{zhang2026epsilonwm}
Haoyi Zhang, Qi~Zhang, Yunfan Ren, Yi~Bin, Lei Zhu, and Heng~Tao Shen.
\newblock $\varepsilon$-{WM}: Error-driven dynamics adaptation across
  fast--slow timescales for world modeling.
\newblock \emph{arXiv preprint arXiv:2611.15215}, 2026{\natexlab{a}}.

\bibitem[Zhang et~al.(2026{\natexlab{b}})Zhang, Xia, Zhang, Shao, Li, and
  Liu]{zhang2026online}
Tianlin Zhang, Weipeng Xia, Lingwei Zhang, Yiyang Shao, Zhongyu Li, and Yun-Hui
  Liu.
\newblock Online learning of heterogeneous locomotion dynamics under
  reinforcement learning policies for precise loco-manipulation.
\newblock \emph{arXiv preprint arXiv:2610.41892}, 2026{\natexlab{b}}.

\end{thebibliography}

\clearpage
\appendix
\section*{\Large Appendix}

{\small
\appcontentsline{app:analysis}{Analysis}
\appcontentsline{app:details}{Experimental details}
\appcontentsline{app:results}{Additional results}
\appcontentsline[1.5em]{app:resq1}{Hidden forces become dynamics}
\appcontentsline[1.5em]{app:resdeterminants}{What reveals the force?}
\appcontentsline[1.5em]{app:resq2}{Keeping prediction and sensing}
\appcontentsline[1.5em]{app:resshift}{The worn robot}
\appcontentsline[1.5em]{sec:adapt}{Disturbance observer}
\appcontentsline[1.5em]{app:reallog}{A real walking log}
\appcontentsline{app:go2w}{Second robot}
\appcontentsline{app:compute}{Compute, assets and impact}
\appcontentsline{app:related}{Comparison with prior work}
}

\section{Analysis}\label{app:analysis}

\paragraph{Derivation of Remark~\ref{prop:selection}.}
We have $v_{t+1} - \hat v_{t+1} = (\delta_t - m_t) - (d_t - m_t)$, where $d_t - m_t$ is a function of the inputs and
$\delta_t - m_t$ has zero mean given them. Hence $\E\|v_{t+1} - \hat v_{t+1}\|^2 = \E\|\delta_t - m_t\|^2 +
\E\|d_t - m_t\|^2$ and, in the same way, $\E\|\delta_t\|^2 = \E\|\delta_t - m_t\|^2 + \E\|m_t\|^2$. Subtracting the
first equation from the second gives~\eqref{eq:prop}.

\paragraph{Side information.}\label{app:caseii}
(i) $F_t$ measured. Consider models $\hat v_{t+1} = f(s_t, a_t, \xi) + W(s_t)\, F_t$, in which the force enters linearly
through a force map $W$ that depends on the state only ($W_\phi$ in~\eqref{eq:forceinput} is a learned one). If the data
follow this form, then $\E_{\mathcal B}[v_{t+1} \mid s_t, a_t, \xi, F_t]$ is affine in $F_t$ at fixed inputs. Where the
force varies at fixed inputs, $\mathrm{Cov}_{\mathcal B}[F_t \mid s_t, a_t, \xi] \succ 0$, the slope $W(s_t)$ is the
regression coefficient of $v_{t+1}$ on $F_t$ and is identified, and the intercept $f$ follows. Because $W$ depends on the
state only, one action with varying force at a state identifies $W$ there, and $f$ is then identified at every
$(s_t, a_t, \xi)$ in the support of $\mathcal B$. At a state, along a direction in which the force varies at no action,
any split between the force term and $f$ fits the data equally well.

The force-free dynamics are also defined for a force
that depends on the state, such as the spring force that the person applies to the robot's hand in hand guidance. A latent
variable learned in place of $F_t$ is not identified in this way. It has no physical zero, so a shift of it by any
function of the inputs, compensated in $f$, fits the data equally well.

(ii) $F_t$ estimated. For one step and $W \approx \Gamma_b$, $W \hat F_t \approx P_t\,(v_{t+1} - \hat v^{\,0}_{t+1} -
\mu)$, where $\hat v^{\,0}_{t+1}$ is the prediction of $f_{\omega_0}$ and $P_t$ is the $\Sigma^{-1}$-weighted projection
onto the columns of $\Gamma_b(s_t)$. With $\tilde v_{t+1}$ the prediction of $f_\omega$ alone, the residual of the
fine-tuned model splits into $(I - P_t)(v_{t+1} - \tilde v_{t+1})$ and $P_t(\hat v^{\,0}_{t+1} + \mu - \tilde v_{t+1})$.
As $P_t$ is a projection, in any fixed weighting the one-step fit draws $f_\omega$ to $f_{\omega_0} + \mu$ along the
columns of $\Gamma_b$ and to the data elsewhere.

This requires that $f_{\omega_0}$ still predicts the robot along these
columns. If the robot has changed, so that $v_{t+1} = v^0_{t+1} + \Delta_t + \Gamma_b F_t$, the estimate contains
$\Gamma_b^{+}(\Delta_t - \mu)$ in addition to $F_t$, where $\Gamma_b^{+}$ is the weighted pseudo-inverse
in~\eqref{eq:estimate}. The part of the change along the columns of $\Gamma_b$ then appears in $\hat F_t$ as a force, and
the fine-tuned model inherits it in these two directions.

We can reduce this label error in two stages. First we fine-tune the original
model on a short undisturbed recording of the changed robot. Then we estimate the force with this adapted model
(Appendix~\ref{app:resshift}). With the measured force the limit does not arise.

\section{Experimental details}\label{app:details}

Table~\ref{tab:settings} lists the settings of our experiments on the G1. The paragraphs below add what the table and
Section~\ref{sec:setup} do not state.

\begin{table}[h]
\centering\small
\caption{\textbf{Settings of fine-tuning and evaluation on the G1.} The second robot uses the same optimizer settings
(Appendix~\ref{app:go2w}).}
\label{tab:settings}
\setlength{\tabcolsep}{6pt}
\begin{tabular}{@{}lp{3.7in}@{}}
\toprule
Setting & Value \\
\midrule
\multicolumn{2}{@{}l}{\emph{Fine-tuning}} \\
Model & multilayer perceptron with 3 hidden layers of 2048 units, layer normalization and SiLU; 8.8 million parameters \\
Updated weights & all dynamics weights; normalization and termination head fixed \\
Optimizer & Adam ($\beta_1 = {}$0.9, $\beta_2 = {}$0.999), no weight decay \\
Learning rate & $10^{-4}$, constant \\
Updates & 3000 \\
Batch & 2048 windows of $k = {}$8 steps, drawn with replacement; 4096, 8192 and 16384 windows for $k = {}$4, 2 and 1 \\
Gradient clipping & norm 1 \\
Held-out data & 10\% of the episodes \\
Force map $W_\phi$ & multilayer perceptron with 2 hidden layers of 256 units and exponential linear units; output layer initialized at zero \\
Seeds & 3 for the main comparisons, 2 for the latent variable, 1 otherwise (see ``Seeds'') \\
\midrule
\multicolumn{2}{@{}l}{\emph{Data}} \\
Simulator & MuJoCo 3.16 with mjlab 1.2; physics step 5\,ms, control step 20\,ms \\
Buffer & 1364 episodes of up to 10\,s (shoves: 2400); 0.63 to 0.69 million transitions on the nominal robot \\
Speed command & 0.3 to 1.0\,m/s, one per episode \\
\midrule
\multicolumn{2}{@{}l}{\emph{Evaluation}} \\
Test episodes & 4096 episodes of 4\,s, simulated on the GPU with MuJoCo Warp 3.8 \\
Force-free replay & 800 episodes of 4\,s \\
Hand guidance & 48 trials \\
\midrule
\multicolumn{2}{@{}l}{\emph{Software and hardware}} \\
Software & Python 3.11, PyTorch 2.14 \\
Hardware & one laptop with an NVIDIA GeForce RTX 5080 Laptop GPU (16\,GB) and an Intel Core Ultra 9 275HX \\
Time per run & median 10 minutes per fine-tuning run, including buffer collection \\
\bottomrule
\end{tabular}
\end{table}

\paragraph{World model.}
We use the world model of a public, unofficial reproduction of SuperMimic~\citep{supermimic_mjlab}, because the
official implementation~\citep{liao2026supermimic} was released without trained weights. It was fit during
motion-tracking training of the Unitree G1 on 40 retargeted motion clips, with randomized physics and without external
forces. Its inputs are the encoded state, the action and the 33-dimensional context $\xi$ (foot friction, 29 joint
calibration offsets, torso center-of-mass shift), and it predicts the normalized state increment. The encoded state has
68 numbers: the height of the base, the direction of gravity, the linear and angular velocity of the base, and the 29
joint positions and velocities. The horizontal position and the heading are not inputs. The model receives no images
and no past states, and it has no latent state. In every run the context is set to nominal values.

\paragraph{Loss and fine-tuning.}
The squared error in~\eqref{eq:loss} is the mean over six state groups of the mean squared error divided by a fixed
scale: base position (0.3), orientation as a rotation vector (0.4), joint positions (0.3), base linear velocity (1.0),
base angular velocity (3.14) and joint velocities (5.0), as in the reproduction~\citep{supermimic_mjlab}. We fine-tune
only the dynamics network and keep the normalization and the termination head fixed. Windows do not cross episode
boundaries. At $k = {}$1, 16384 windows per update keep the number of predicted states per update equal.

\paragraph{Force-input models.}
The learned force map $W_\phi$ is the output of a network with two hidden layers of 256 units, divided by 50\,N. Its
output layer starts at zero, and it is fit jointly with $f_\omega$ by~\eqref{eq:loss}. For the estimated-force model,
the original model is calibrated on 100 undisturbed episodes (about 16 minutes) from a different seed than $\mathcal B$,
and its force estimate labels every transition of $\mathcal B$.

\begin{table}[h]
\centering\small
\caption{\textbf{External forces in the fine-tuning buffers.} Tugs, pulses and shoves start 1 to 2.5\,s after the
previous one ended, in a random horizontal direction relative to the robot's heading. Episodes: probability that an
episode contains forces.}
\label{tab:data}
\setlength{\tabcolsep}{3.5pt}
\begin{tabular}{@{}lllll@{}}
\toprule
Buffer & Body & Force & Duration & Episodes \\
\midrule
Undisturbed & --- & --- & --- & 0\% \\
Tugs & left hand & 10 to 50\,N & 0.2 to 1\,s & 100, 10, 2\% \\
Pulses & left hand & 20 to 60\,N & 0.1\,s & 100\% \\
Tether & left hand & 25\,N back & always & 100\% \\
Shoves & torso & 100 to 500\,N & 0.1\,s & 100\% \\
\bottomrule
\end{tabular}
\end{table}

\paragraph{Buffers.}
Table~\ref{tab:data} lists the external forces in each fine-tuning buffer. The episodes have no sensor noise and end
early when the robot falls. In 70\% of them, a fixed residual policy adds a correction to the controller's action; it
was trained in earlier work through the original world model to reduce falls after pushes. Shoves make most episodes
end in a fall (1954 of 2400), so this buffer uses 2400 episodes.

\paragraph{Test episodes.}
The speed command switches every 1 to 2\,s among 0, 0.3, 0.6, 0.9 and 1.2\,m/s. Sensor noise has standard deviations of
5\,mm for the base position, 0.005 for the orientation quaternion, 2\,mrad for the joint positions, 0.05\,m/s for the
base linear velocity, 0.02\,rad/s for the base angular velocity and 0.1\,rad/s for the joint velocities. Each test force
is horizontal and constant for 1\,s and starts 1.5 to 2.5\,s into the episode. The episodes are divided evenly over the
body (left hand, torso or pelvis) and the force size (0, 5, 10, 20, 40 and 60\,N). Pelvis forces are not scored. The
rollout error is averaged over the 32 steps of a rollout, the reproduction's imagination horizon. The held-out error is
the loss~\eqref{eq:loss} per step on 10\% of a model's own buffer, on the world model's normalized scale, so it is not
comparable with the other errors.

\paragraph{Force estimate and detection.}
Every model estimates forces by~\eqref{eq:estimate}, averaged over 0.2\,s, with the same rigid-body force map $\Gamma_b$
and its own $\mu$ and $\Sigma$. $\Gamma_b$ is computed from the rigid-body model at the configuration $q_t$, with the
joint position controllers as springs and dampers, the feet in ground contact as equality constraints, and the force at
the center of mass of the body. The calibration episodes walk at 0.6\,m/s for the sensing test and with changing speed
commands for hand guidance. Those of the sensing test carry forces of the same sizes as the test episodes; $\mu$,
$\Sigma$ and the detection threshold use their steps before the force and from 0.5\,s after it ended. The threshold
gives 1\% false alarms per 0.1\,s window. $\kappa$ uses 50 of the episodes of each combination, and detection uses all
of them.

\paragraph{Force-free replay.}
The 800 episodes have no noise and use the command switching of the sensing test. The copy of the simulator includes
the solver's warm start, so the copy and the original agree exactly on steps without a force. For
Remark~\ref{prop:selection}, 400 episodes of the tug buffer distribution are simulated the same way with new seeds;
half of them fit a regressor of $\delta_t$ from $(s_t, a_t)$, which estimates $m_t$, and the other half are used for
evaluation.

\paragraph{Expected force and regenerated actions.}
A regression network with two hidden layers of 512 units predicts the recorded force from $(s_t, a_t)$ on each buffer,
or from $s_t$ alone for the state part of~\eqref{eq:split}. For regenerated actions, the walking controller computes
the actions inside each window from the model's own predicted states, so they contain no reaction to an unpredicted
force. On recorded states, the regenerated action equals the recorded one. The regenerated actions are not
differentiated through.

\paragraph{Latent variable and models trained from scratch.}
For the latent variable, we replace $F_t$ in~\eqref{eq:forceinput} by a two-dimensional variable, which an encoder with two hidden layers of 256 units infers
from the last 10 recorded states and actions, and set it to zero in use (Appendix~\ref{app:caseii}). Of the models
trained from scratch, a two-layer recurrent network (512 units) reads the last ten control steps of state and action
and predicts the next velocity; the same network reading only the current step is the memoryless model. Both are
trained with the one-step squared error for 20{,}000 updates of 1024 samples. Narrow data are the second seed's
undisturbed and tug buffers. Exploratory data add Gaussian noise of standard deviation 0.3 to the controller's actions.
The stochastic latent model is a recurrent state-space model as in Dreamer~\citep{hafner2025mastering}, with a gated
recurrent unit of 512 units and a Gaussian latent of 32 dimensions, trained for 10{,}000 updates on the exploratory
buffers.

\paragraph{Worn robot.}
The wear is the largest we tried before falls became frequent. On the worn robot we collect 100 undisturbed and 1364
tug episodes, of which 439 end in a fall (234 on the nominal robot). Undisturbed models are fine-tuned on the 100
episodes with 1000 updates, or on 1364 episodes with 3000 updates, with one speed command per episode or with a command
that switches as in the test. $\Gamma_b$ keeps the nominal robot, and the force-input models read forces through their
learned maps $W_\phi$. To measure the worn robot's true force map, we copy the simulator at every control step of hand
guidance and step the copy with an extra 20\,N force at the hand.

\paragraph{Retention baselines.}
The weight anchor~\citep{li2018explicit} adds $\lambda \|\omega - \omega_0\|^2$ to the loss, with $\lambda$ of
$2 \cdot 10^{-6}$, $2 \cdot 10^{-5}$ and $2 \cdot 10^{-4}$. Early stopping ends fine-tuning after 100 or 300 of the 3000
updates. Dropping flagged steps removes every step at which the original model's 0.1\,s mean force estimate exceeds its
99th percentile on undisturbed walking, widened by 0.2\,s on each side, which keeps 21.5\% of the steps.

\paragraph{Disturbance observer.}
ADAPT~\citep{lyu2026adapt} estimates the disturbance torque with a momentum observer, which compares the robot's
measured momentum with the one that the nominal rigid-body model predicts from the proportional-derivative torques of
the commanded joint targets. We load its observer unchanged from its public code and run it at the 50\,Hz control rate.
As released, it has gain 3 and a 1\,Hz second-order low-pass filter. We also run it without the filter at gain 3, and
in a fast setting with gain 10 and no filter. A force $F$ at the hand enters the observer's output as $J^\top F$, with
$J$ the translational Jacobian at the hand, and the hand force follows from~\eqref{eq:estimate} with this output in
place of $e_t$ and $J^\top$ in place of $\Gamma_b$, calibrated like the world models.

\paragraph{Hand guidance.}
The person is tied to the robot by a spring and damper with stiffness 50 to 200\,N/m and damping 50 to 150\,N\,s/m,
which act along the robot's heading, and the force on the left hand is limited to 60\,N. The speed changes lie between
0.3 and 1.0\,m/s. The robot integrates its estimate of the forward force into its speed command with a gain of
0.05\,(m/s$^2$)/N, set once on the applied force. The pull is the root mean square of the 1\,s average of the force the
person applies. As references, the robot also uses the applied force, no force sensing, or a rigid-body simulator in
place of the world model, whose link masses are off by up to 10\% and whose joint armatures by up to 30\%. The guidance
correlation uses 21 world models: the original model, three seeds each of the four main models, and the models of the
other buffers.

\paragraph{Seeds.}
A seed sets the episodes of a buffer, the held-out split and the order of the batches. All fine-tuned models start from
the same original weights and are tested on the same episodes. The hidden layers of the force map use the default
initialization of PyTorch, which we did not seed, so the force-input runs are not exactly repeatable. The main
comparisons on the nominal robot, the worn robot and the Go2-W use three seeds, the latent model two, and all other
conditions one; the tables list the seeds per row.

\section{Additional results}\label{app:results}

The first four parts of this section follow the result sections of the main text (Sections~\ref{sec:q1}
to~\ref{sec:shift}), and the fifth gives the comparison with a disturbance observer from Section~\ref{sec:shift} in full.
These parts give the full versions of the main tables, the side conditions and the single runs.

\subsection{Hidden forces become dynamics}\label{app:resq1}

\begin{table}[t]
\centering\footnotesize
\caption{\textbf{Full version of Table~\ref{tab:main}, with the estimation errors.} G1, means over three seeds
(original model: one). $\kappa$ (1: unit gain along the applied force, 0: none) and root mean square error (RMSE) for a 20\,N force 0.4 to
1.0\,s after onset, 50 test episodes per body. Detected: share of about 228 test episodes in which a 20\,N hand force is
detected within 0.5\,s at 1\% false alarms per 0.1\,s window; no model detects a 20\,N torso force. $\alpha$: share of
the effect of a removed 20\,N force that the model still predicts, along that effect (0: force-free, 1: fully
expected). Prediction: one-step velocity RMSE per component on undisturbed walking with switching commands, without
sensor noise (other variants: Table~\ref{tab:errors}).}
\label{tab:mainfull}
\setlength{\tabcolsep}{4pt}
\begin{tabular}{@{}lcccccccc@{}}
\toprule
 & \multicolumn{3}{c}{Hand, 20\,N} & \multicolumn{3}{c}{Torso, 20\,N} & Hand & \\
\cmidrule(lr){2-4}\cmidrule(lr){5-7}
World model & $\kappa$ & RMSE (N) & $\alpha$ & $\kappa$ & RMSE (N) & $\alpha$ & detected & Prediction \\
\midrule
Original model & 0.96 & 2.5 & $-$0.02 & 0.78 & 7.5 & 0.14 & 100\% & 0.096 \\
Undisturbed model & 0.98 & 2.9 & $-$0.06 & 0.87 & 7.2 & 0.09 & 98\% & 0.085 \\
Hidden-force model & 0.10 & 18.0 & 0.95 & 0.77 & 7.2 & 0.10 & 2\% & 0.063 \\
Measured-force model & 0.89 & 4.8 & 0.15 & 0.88 & 5.3 & 0.11 & 100\% & 0.056 \\
\rowcolor{ours}Estimated-force model (ours) & 0.83 & 5.4 & 0.19 & 0.87 & 5.6 & 0.12 & 100\% & 0.057 \\
Hidden-force model, shoves & 1.07 & 4.3 & $-$0.22 & 0.12 & 24.0 & 1.26 & 100\% & 0.091 \\
Measured-force model, shoves & 0.93 & 3.4 & $-$0.01 & 0.95 & 4.7 & 0.00 & 100\% & 0.064 \\
\bottomrule
\end{tabular}
\end{table}

\paragraph{Estimation errors.}
Table~\ref{tab:mainfull} extends Table~\ref{tab:main} with the root mean square error of the force estimate at both
bodies. At the hand, every model that keeps the sensitivity estimates a 20\,N force with an error of 2.5 to 5.4\,N,
against 18.0\,N for the hidden-force model. At the torso, the hidden-force model on shoves has an error of 24.0\,N, larger
than the 20\,N of an estimate that is always zero. Its estimate falls 17.3 to 17.8\,N short along the force and scatters
with a standard deviation of 12.1 to 12.7\,N along it and 10.3 to 11.1\,N across it, against 4.0 to 4.7\,N for the
original and undisturbed models.

\begin{table}[t]
\centering\footnotesize
\caption{\textbf{Absorption at both bodies.} $\alpha$: the share of the one-step effect of a 20\,N force that a model
still predicts when the force is removed from the simulator, measured along that effect (a regression slope), 0.4 to
1.0\,s after onset (0: force-free dynamics, 1: the full effect of the absent force). Plain: Euclidean norm of the
velocity; whitened: weighted by the inverse covariance of the model's own force-free prediction error. Means over
seeds; 300 episodes per body. $\alpha$ has no fixed zero, so each value is read against the undisturbed model.
$^\ast$Whitened: first seed only.}
\label{tab:forcefree}
\setlength{\tabcolsep}{4pt}
\begin{tabular}{@{}lccc@{}}
\toprule
 & & \multicolumn{2}{c}{$\alpha$, plain / whitened} \\
\cmidrule(lr){3-4}
Model & Seeds & Hand force & Torso force \\
\midrule
Original model & 1 & $-$0.02 / $-$0.01 & 0.14 / 0.05 \\
Undisturbed model & 3 & $-$0.06 / $-$0.02 & 0.09 / 0.02 \\
Hidden-force model & 3 & \textbf{0.95} / \textbf{0.92} & 0.10 / 0.06 \\
Measured-force model & 3 & 0.15 / 0.14 & 0.11 / 0.04 \\
\rowcolor{ours}Estimated-force model (ours) & 3 & 0.19 / 0.19 & 0.12 / 0.03 \\
Hidden-force model, shoves & 3 & $-$0.22 / $-$0.30 & \textbf{1.26} / \textbf{0.82} \\
\quad same, $k = {}$1 & 3 & 0.02 / 0.03 & 0.42 / 0.41 \\
Measured-force model, shoves & 3$^\ast$ & $-$0.01 / $-$0.05 & 0.00 / $-$0.02 \\
Rigid-body simulator & --- & 0.00 / --- & $-$0.03 / --- \\
\bottomrule
\end{tabular}
\end{table}

\paragraph{Absorption.}
Table~\ref{tab:forcefree} gives $\alpha$ at both bodies, in the plain form of~\eqref{eq:alpha} and
weighted by the inverse covariance of each model's own force-free prediction error. The models fine-tuned with hidden forces absorb the most in both
forms, 0.95 and 0.92 at the hand after tugs and 1.26 and 0.82 at the torso after shoves. One-step training on shoves
lowers the torso absorption to 0.42 and 0.41, and the rigid-body simulator absorbs nothing (0.00 and $-$0.03). Over 30
combinations of a model and the body at which its buffer had forces, $\alpha$ tracks $1 - \kappa$ (rank correlation 0.93).

\begin{table}[t]
\centering\footnotesize
\caption{\textbf{Prediction error in four variants.} One-step prediction error per velocity component on undisturbed
walking. No noise: the force-free $\alpha$ episodes, with speed commands that switch every 1 to 2\,s or with a constant
command. With noise: the test episodes, one and eight steps ahead. Means over seeds.}
\label{tab:errors}
\setlength{\tabcolsep}{2.5pt}
\begin{tabular}{@{}lccccc@{}}
\toprule
 & & \multicolumn{2}{c}{No noise, 1 step} & \multicolumn{2}{c}{With noise} \\
\cmidrule(lr){3-4}\cmidrule(lr){5-6}
Model & Seeds & Switching & Constant & 1 step & 8 steps \\
\midrule
Original model & 1 & 0.096 & 0.082 & 0.286 & 0.236 \\
Undisturbed model & 3 & 0.085 & 0.027 & 0.296 & 0.233 \\
Hidden-force model & 3 & 0.063 & 0.040 & 0.288 & 0.220 \\
Measured-force model & 3 & 0.056 & 0.035 & 0.269 & 0.207 \\
\rowcolor{ours}Estimated-force model (ours) & 3 & 0.057 & 0.035 & 0.270 & 0.207 \\
Hidden-force model, shoves & 3 & 0.091 & 0.058 & 0.333 & 0.235 \\
Measured-force model, shoves & 3 & 0.064 & 0.043 & 0.265 & 0.206 \\
\bottomrule
\end{tabular}
\end{table}

\paragraph{Prediction error.}
Table~\ref{tab:errors} gives the prediction error of the models in Table~\ref{tab:main} in four variants; the main text
uses the first. Without noise and at a constant command, the undisturbed model
predicts best, with 0.027 per component one step ahead, against 0.035 for both force-input models and 0.040 for the
hidden-force model. With changing commands the order reverses (0.085, against 0.056, 0.057 and 0.063; original model
0.096), and the undisturbed model, a baseline of the same size and recipe, is third worst. Its buffer holds one command
per episode, whereas the tugs make the robot change its speed. On the noisy test the force-input models have errors of 0.27 one step and 0.21 eight steps ahead,
against 0.29 and 0.24 for the original model and 0.30 and 0.23 for the undisturbed model. Without noise, one-step and
eight-step errors are equal.

\paragraph{Error decomposition.}
For Remark~\ref{prop:selection}, the regressor of $\delta_t$ from $(s_t, a_t)$ estimates $m_t$ on a fresh tug buffer
with $R^2 = {}$0.91. On this buffer, the hidden-force models fine-tuned on tugs in every episode predict better than the
exact force-free simulator, by 0.36 to 0.39 times $\E\|m_t\|^2$ at $k = {}$8 and 0.53 times at $k = {}$1. Along $\delta_t$
they contain the expected force almost exactly: $\E[d_t^\top \delta_t] / \E\|m_t\|^2$ is 1.00 to 1.02.

\paragraph{Onset.}
Figure~\ref{fig:timecourse} shows the sensitivity at each step after a force starts, for the models
fine-tuned on hand tugs, hand pulses and torso shoves. At step 0, every model recovers 0.93 to 1.10 of a new force. The
hidden-force model on tugs then falls to 0.43, 0.16 and 0.07 at 20, 40 and 60\,ms, once the state shows the force and the model expects it. On the Go2-W, hidden pulls lower the sensitivity from 1.21 for the undisturbed model to
0.58\,$\pm$\,0.00, and the regressor of the pull from the world model's inputs also predicts this loss over time, within
0.04 to 0.08 of the measured sensitivity in every 0.1\,s interval (Appendix~\ref{app:go2w}). Both
force-input models keep it there, in one seed each (Table~\ref{tab:go2w}).

\begin{table}[t]
\centering\footnotesize
\caption{\textbf{Velocity models trained from scratch.} Recurrent: reads the last 0.2\,s of states and actions;
memoryless: the current step only. Narrow: the second seed's buffers, collected at one command per episode; exploratory:
the same with action noise. Memoryless exploratory rows: means over three seeds; other rows: one seed. $\kappa$ at the
hand for 20\,N, 0.4 to 1.0\,s after onset, and in parentheses at step 1 (20\,ms); $\alpha$ plain. $^\dagger$The
original model fine-tuned on the narrow undisturbed buffer, for reference.}
\label{tab:scratch}
\setlength{\tabcolsep}{4pt}
\begin{tabular}{@{}lllccc@{}}
\toprule
Model & Data & Tugs & $\kappa$ (step 1) & $\alpha$ & Detected \\
\midrule
Recurrent & narrow & none & 0.03 (0.36) & 0.96 & 0\% \\
Recurrent & narrow & hidden & 0.09 (0.13) & 0.93 & 0\% \\
Memoryless & narrow & none & 0.09 (0.41) & 0.89 & 0\% \\
Memoryless & narrow & hidden & 0.10 (0.20) & 0.93 & 0\% \\
Memoryless & exploratory & none & \textbf{0.94} (0.98) & \textbf{0.01} & 80\% \\
Memoryless & exploratory & hidden & \textbf{0.17} (0.79) & \textbf{0.90} & 75\% \\
Recurrent & exploratory & none & 0.95 (0.98) & 0.00 & 78\% \\
Recurrent & exploratory & hidden & 0.05 (0.10) & 0.95 & 0\% \\
\midrule
Original$^\dagger$ & narrow & none & 0.98 & $-$0.06 & 98\% \\
\bottomrule
\end{tabular}
\end{table}

\paragraph{Models trained from scratch.}
We also trained networks from scratch (Table~\ref{tab:scratch}).
On narrow data they recover little of a sustained force even without hidden forces. They are fully sensitive at step 0
(0.95) and lose the force within 40\,ms. Once their data let them sense the force, hidden tugs remove it in the same way. With exploration noise, the memoryless model recovers 0.94\,$\pm$\,0.01 of a
sustained hand force, and hidden tugs cut this to 0.17\,$\pm$\,0.01 ($\alpha = {}$0.90). It loses the force more slowly after
onset than the hidden-force model (0.79 at 20\,ms and 0.39 at 60\,ms, against 0.43 and 0.07), so it still detects a
20\,N force at onset in 63 to 82\% of the episodes (75\% over three seeds), but the sustained estimate is lost. The
recurrent model with its 0.2\,s history absorbs 0.95 of the force after hidden tugs (one seed). It is blind already at
step 1 (0.10) and detects none of the 20\,N forces.

\paragraph{A stochastic latent model.}
The recurrent state-space model (Appendix~\ref{app:details}), trained from scratch on the exploratory buffer without
forces, recovers 0.95 of a 20\,N hand force at the first step and 0.00 of a sustained one ($\alpha = {}$1.02, one seed).
Its filter reads the force's effect from the recorded states. The same model trained on hidden tugs or with the force
as an input absorbs as much ($\alpha$ of 0.96 for both), so fine-tuning did not change its sensing in this use. We did
not test prediction from a latent state filtered before the force.

\subsection{What reveals the force?}\label{app:resdeterminants}

\begin{table}[t]
\centering\footnotesize
\caption{\textbf{Sensitivity of hidden-force models by buffer, horizon and regenerated actions.} Hand or torso $\kappa$ (20\,N, 0.4 to 1.0\,s after onset) of hidden-force models, the $\kappa$ predicted from
the expected force alone, and $\alpha$ (above 1 when the prediction overshoots). Episodes: probability that an
episode contains forces. $^*$The tether acts in every episode, so test states without it lie outside the buffer and
the regressor extrapolates (1.40). $^\dagger$Actions regenerated inside each training window.}
\label{tab:determinants}
\setlength{\tabcolsep}{4pt}
\begin{tabular}{@{}lccccc@{}}
\toprule
Hidden force in $\mathcal B$ & Episodes & $k$ & Seeds & $\kappa$ (predicted) & $\alpha$ \\
\midrule
Tugs & 100\% & 8 & 3 & 0.10 (0.14) & 0.95 \\
Tugs & 10\% & 8 & 1 & 0.11 (0.13) & 0.92 \\
Tugs & 2\% & 8 & 3 & 0.14 (0.13) & 0.89 \\
Tugs & 100\% & 1 & 1 & 0.08 (0.14) & 0.93 \\
Pulses, 0.1\,s & 100\% & 8 & 1 & 0.40 (1.03) & 0.81 \\
Pulses, 0.1\,s & 100\% & 1 & 1 & 0.59 (1.03) & 0.27 \\
Shoves, 0.1\,s & 100\% & 8 & 3 & 0.12 (0.83) & 1.26 \\
Shoves, 0.1\,s & 100\% & 1 & 3 & 0.48 (0.83) & 0.42 \\
Shoves, 0.1\,s & 100\% & 2 & 1 & 0.45 (0.83) & 0.51 \\
Shoves, 0.1\,s & 100\% & 4 & 1 & 0.31 (0.83) & 0.93 \\
Shoves, regenerated$^\dagger$ & 100\% & 8 & 3 & 0.42 (0.83) & 0.51 \\
Tugs, regenerated$^\dagger$ & 100\% & 8 & 3 & 0.10 (0.14) & 0.92 \\
Tether, constant & 100\% & 8 & 1 & 0.75 (---$^*$) & 0.10 \\
\bottomrule
\end{tabular}
\end{table}

\paragraph{The state.}
Table~\ref{tab:determinants} gives every hidden-force condition. For sustained tugs, the regressor's predicted sensitivity lies within 0.06 of the measured one for every tug buffer, so
the bias is the expected force~\eqref{eq:mean}.
The state alone explains the same share of the hidden force as state and action together, with $R^2$ of 0.93 for tugs,
0.78 for shoves and 0.79 for pulses, and at one step the action adds at most 0.01 to $R^2$. We also varied how often the tugs occur. With tugs in 2\% of the episodes (0.4 to 0.5\% of the
transitions), $\kappa = {}$0.14\,$\pm$\,0.02, $\alpha = {}$0.89\,$\pm$\,0.02 and detection is 1 to 18\%; with tugs in 10\% of the
episodes, detection is 2\%. Mixing in undisturbed data, as replaying earlier data would, does not remove the bias at these proportions.

\paragraph{Brief forces.}
For forces of 0.1\,s, the expected force predicts that the sensitivity returns after the force ends (1.03 for pulses,
0.83 for shoves). The pulse and shove models nevertheless recover only 0.40 and 0.12 at $k = {}$8, and 0.59 and
0.48\,$\pm$\,0.02 at $k = {}$1, while the tug models stay blind at $k = {}$1 (0.08). For shoves the sensitivity declines
steadily as the training horizon grows. It is 0.48 at $k = {}$1, 0.45 at $k = {}$2, 0.31 at $k = {}$4 and 0.12 at $k = {}$8.

\paragraph{Regenerated actions.}
When we regenerate the actions, the action channel is removed. The shove models' torso sensitivity rises to
0.42\,$\pm$\,0.03 and $\alpha$ falls from 1.26 to 0.51\,$\pm$\,0.02, while the tug models stay at 0.10\,$\pm$\,0.01. The recorded actions thus
carry the controller's reaction to a brief hidden force through the training window, but they explain only a third to a
half of the loss. The rest is shared with $k = {}$1 and may come from the regressor, which extrapolates: the 20\,N, 1\,s
test force lies outside the pulse and shove buffers. To check whether the regressor's size is the cause, we fit it at the world model's size
(three layers of 2048 units). It predicts a sensitivity of 0.89 to 0.91 for shoves and 1.14 for pulses, so the gap
between the measured 0.42 to 0.48 and the prediction remains.

\paragraph{Constant force.}
Before calibration, the model fine-tuned with the 25\,N backward tether reports a 22\,N forward force on undisturbed
walking, because the tether force it expects is absent. Of all hidden-force models, the tether model reduces its held-out error
the most (0.0087 to 0.0001). After calibration its $\kappa$ is 0.75, and 0.79 for forces of 20\,N and more from any
direction, so for a constant force the calibration offset removes most of the bias. The regressor cannot predict this
sensitivity, because test states without the tether lie outside its buffer (Table~\ref{tab:determinants}).

\subsection{Keeping prediction and sensing}\label{app:resq2}

\paragraph{Labels and learned map.}
The original model's force estimate recovers 1.00 of the true force on the noise-free fine-tuning buffer and 0.96 on the
noisy test episodes, so it can stand in for the measured force. With the force supplied, the force-input
models reach a held-out error of 0.0005 on their own buffer, below the 0.0007 of the hidden-force model. On the nominal
robot the learned force map reads the force less accurately than $\Gamma_b$. With $W_\phi$ in place of
$\Gamma_b$, the force error of the measured-force models is 6.5 against 4.8\,N at the hand and 4.8 against 4.7\,N at the
torso.

\begin{figure}[t]
\centering
\includegraphics[width=\linewidth]{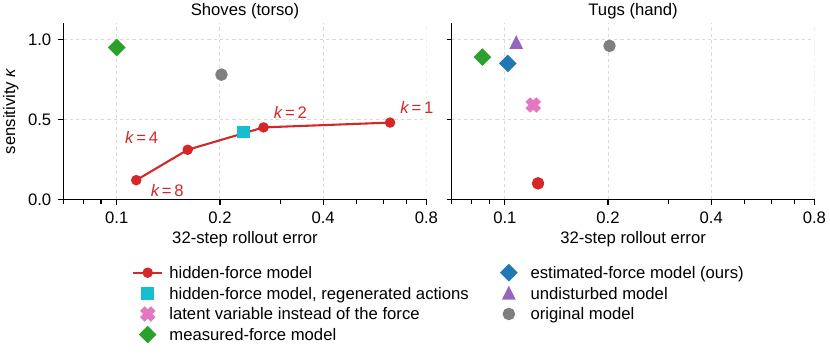}
\caption{\textbf{Sensitivity and rollout error of the shove and tug models.} Sensitivity against the 32-step open-loop rollout error (Section~\ref{sec:setup}); up and to the left is better.
Left: models fine-tuned on shoves, means over three seeds for $k = {}$1, $k = {}$8, regenerated actions and the
measured-force model; right: on tugs. Other points one seed. The latent model absorbs about half of a sustained force
and rolls out like the hidden-force model.}
\label{fig:tradeoff}
\end{figure}

\paragraph{Long rollouts.}
Figure~\ref{fig:tradeoff} plots the sensitivity against the 32-step rollout error. For the shove models, we get a higher sensitivity only at a higher rollout error. Regenerated actions raise it from 0.12 to 0.42 at 2.0 to 3.5 times the
rollout error of the $k = {}$8 model on recorded actions, $k = {}$4 to 0.31 at 1.4 to 1.6 times, and $k = {}$1 to 0.48 at 5.5
to 8.9 times. These ratios hold for changing and for constant commands. After tugs, regenerated actions restore nothing
(0.10). The measured-force model on shoves, fit at $k = {}$8 on recorded actions,
recovers 0.95\,$\pm$\,0.01 at the torso and rolls out with 0.100\,$\pm$\,0.006, against 0.114\,$\pm$\,0.009 for the
hidden-force models (0.076 for both at a constant command). On tugs, the measured-force and estimated-force models roll
out with 0.086 and 0.102, against 0.125 (single seeds). We did not test rollouts with the controller acting on predicted states.

\paragraph{Latent variable instead of the force.}
We tested a latent variable in place of the force (two seeds, one encoder). With the
latent set to zero, the model detects 100\% of 20\,N hand forces and recovers 0.98 to 1.00 of the force in the first
0.2\,s. It still absorbs 0.44 to 0.46 of a removed hand force, and its sensitivity is 0.59 (error 8.7\,N), against 0.83
to 0.89 with a force input. Its prediction error matches that of the force-input models (0.058 without noise with
changing commands; 0.267 and 0.271 one step ahead with noise), but its 32-step rollouts are as poor as the hidden-force
model's (0.121 and 0.126 against 0.125). A linear fit of the true force from the latent explains 0.52 and 0.50 of its
variance on steps with a tug in the robot's heading frame, against 0.11 and 0.10 in the world frame, so the latent holds
the force in a frame fixed to the robot.

\begin{figure}[t]
\centering
\includegraphics[width=\linewidth]{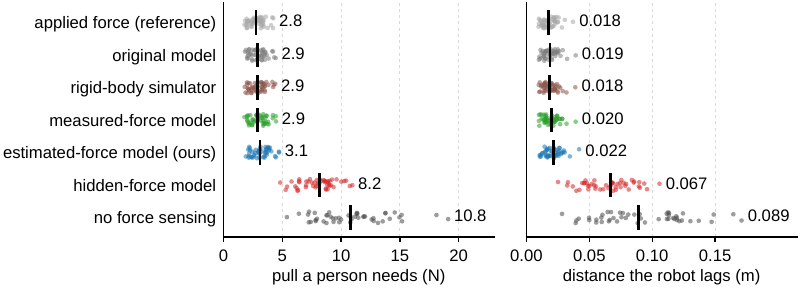}
\caption{\textbf{Hand guidance on the nominal robot.} First seed, 48 trials per force source, each with its own speed
profile and coupling stiffness. Left: pull, the force the person must apply (root mean square of its 1\,s average).
Right: distance by which the robot lags the person. Dots are trials, bars are medians.}
\label{fig:effort}
\end{figure}

\paragraph{Hand guidance on the nominal robot.}
Figure~\ref{fig:effort} shows the pull and the distance by which the robot lags the person in every trial. A simulated
person needs a median pull of 8.3\,N (seed mean) with the hidden-force model, 2.9 and 3.1\,N with the measured-force and
estimated-force models, 2.9\,N with the original model and the rigid-body simulator, and 10.8\,N without force sensing.
Over seeds, the pull is 8.2 to 8.4\,N (hidden), 2.9\,N (measured) and 3.1 to 3.2\,N (estimated), and per trial the
estimated-force model needs 1.06 times the pull of the measured-force model (median). The robot lags by 0.067\,m with
the hidden-force model and by 0.020 to 0.022\,m with the force-input models. No robot fell.

Over the 21 world models
listed in Appendix~\ref{app:details}, the pull falls as $\kappa$ rises (rank correlation $-$0.87, linear correlation $-$0.96), as
expected, because $\kappa$ scales the fixed gain.

\subsection{The worn robot}\label{app:resshift}

\begin{table}[t]
\centering\footnotesize
\caption{\textbf{Full results on the worn robot.} Full version of Table~\ref{tab:worn}. Prediction: one-step error per velocity
component on undisturbed walking with changing commands, without and with sensor noise. $\alpha$ and detection of a
20\,N hand force use no force map. Pull: median over the same 48 guidance trials; 1\,s error: median error of the 1\,s
mean force estimate in guidance (first seed). Force-input models use $W_\phi$; the true force map is measured on the
worn robot at 20\,N. Bold: the two best values in Detected, Pull and 1\,s error.}
\label{tab:shift}
\setlength{\tabcolsep}{4pt}
\begin{tabular}{@{}lccccccc@{}}
\toprule
 & & \multicolumn{2}{c}{Prediction} & & & & \\
\cmidrule(lr){3-4}
Model & Seeds & no noise & noise & $\alpha$ & Detected & Pull (N) & 1\,s error (N) \\
\midrule
\multicolumn{8}{@{}l}{\emph{Original model}} \\
\quad rigid-body map & 1 & 0.343 & 0.438 & $-$0.26 & 90\% & 3.53 & 1.80 \\
\quad true force map & 1 & 0.343 & 0.438 & $-$0.26 & 90\% & 3.55 & 2.62 \\
\multicolumn{8}{@{}l}{\emph{Undisturbed model}} \\
\quad 100 episodes & 1 & 0.150 & 0.357 & 0.04 & 82\% & 3.73 & --- \\
\quad 1364 episodes & 1 & 0.154 & 0.378 & 0.24 & 82\% & 3.84 & 1.92 \\
\quad 1364 episodes, switching & 3 & 0.115 & 0.340 & 0.15 & 96\% & 3.83 & 2.00 \\
\midrule
Hidden-force model & 3 & 0.129 & 0.293 & 0.83 & 14\% & 7.41 & --- \\
\multicolumn{8}{@{}l}{\emph{Hidden force with a retention baseline}} \\
\quad anchor, $\lambda = 2 \cdot 10^{-6}$ & 1 & 0.129 & 0.294 & 0.83 & 15\% & --- & --- \\
\quad anchor, $\lambda = 2 \cdot 10^{-5}$ & 1 & 0.131 & 0.287 & 0.82 & 19\% & --- & --- \\
\quad anchor, $\lambda = 2 \cdot 10^{-4}$ & 1 & 0.135 & 0.275 & 0.81 & 28\% & --- & --- \\
\quad early stopping, 100 updates & 1 & 0.148 & 0.267 & 0.76 & 27\% & --- & --- \\
\quad early stopping, 300 updates & 1 & 0.136 & 0.262 & 0.82 & 40\% & --- & --- \\
\quad dropping flagged steps & 1 & 0.140 & 0.390 & 0.28 & 79\% & --- & --- \\
\midrule
Measured-force model & 3 & 0.124 & 0.285 & 0.15 & \textbf{100\%} & \textbf{3.12} & \textbf{1.26} \\
\rowcolor{ours}Estimated-force model (ours) & 3 & 0.125 & 0.287 & 0.10 & \textbf{100\%} & \textbf{3.36} & \textbf{1.59} \\
\midrule
Applied force / no sensing & --- & --- & --- & --- & --- & 2.77 / 7.73 & --- \\
\bottomrule
\end{tabular}
\end{table}

\paragraph{Prediction.}
In a preliminary run, nine changes of joint damping, joint friction and hand payload
under which the controller still walked raised the original model's prediction error up to fourfold, while its force
estimate on undisturbed walking rose only to at most 1.8\,N (nominal robot: 0.3 to 0.5\,N). On the worn robot used in
the paper, the original model's one-step error rises from 0.096 to 0.343 with changing commands and from 0.082 to 0.325
at a constant command, and its held-out eight-step error rises from 0.0002 to 0.0026. Fine-tuning on the tug recordings
reduces the error 2.7 to 2.8 times (Table~\ref{tab:shift}), but it still reaches about twice the prediction error on the
worn robot as on the nominal robot (0.122 to 0.129 against 0.056 to 0.063).

\paragraph{Undisturbed recordings.}
We also fine-tuned on undisturbed recordings of different sizes and commands. Fine-tuning
on the 100 undisturbed episodes alone predicts 1.16 to 1.23 times worse than the models fine-tuned on the tug buffer. A
recording of the tug buffer's size (1364 episodes, 3000 updates) with one command per episode predicts no better: 0.154,
1.24 times worse than the force-input models, although at a constant command its 0.105 is the best of all models. The
same recording with switching commands predicts best without noise (0.114 to 0.115 over three seeds; constant command
0.106 to 0.107). Its commands also make the robot fall more often: 73 to 85 of its 1364 episodes end in a fall, against
2 with one command per episode.

\paragraph{Sensor noise.}
With sensor noise, every model fine-tuned on the full tug recordings predicts better (0.262 to 0.295)
than every model fine-tuned on an undisturbed recording (0.334 to 0.378), so the order of the recordings reverses. For the switching recording, the one-step and
eight-step errors with noise are 0.334 to 0.343 and 0.227 to 0.229, against 0.284 to 0.295 and 0.206 to 0.214 for the
models fine-tuned on the tug recordings.

\paragraph{Sensing after undisturbed recordings.}
The model fine-tuned on the 100 undisturbed episodes and the recording with one command per episode both detect 82\% of
20\,N hand forces, and the switching recording detects 95 to 98\%. The recording with one command per episode absorbs
0.24 of a removed hand force although it never saw one. Absorption has no fixed zero, and models without hidden forces
span $\alpha$ from $-$0.26 to 0.24, so we do not read differences of this size among them. Compared with the
switching undisturbed model, the estimated-force model uses the interaction logs as they are and learns a force map
(pull 3.36 against 3.83\,N).

\paragraph{Retention baselines.}
We ran each retention baseline once (Table~\ref{tab:shift}). None keeps the detection at the force-input models'
prediction error. Under every weight anchor and early-stopping setting, the model absorbs 0.76 to 0.83 of a
removed force and detects 15 to 40\% of 20\,N hand forces; at the strongest anchor it still absorbs 0.81 and detects
28\%. After only 100 updates, $\alpha$ is already 0.76, so the model learns the expected force early and with a small weight
change. Dropping flagged steps keeps 21.5\% of the steps and detects 79\% of 20\,N hand forces at a prediction error of
0.140, against 100\% and 0.125 for the estimated-force model, which uses the full logs.

\begin{figure}[t]
\centering
\includegraphics[width=\linewidth]{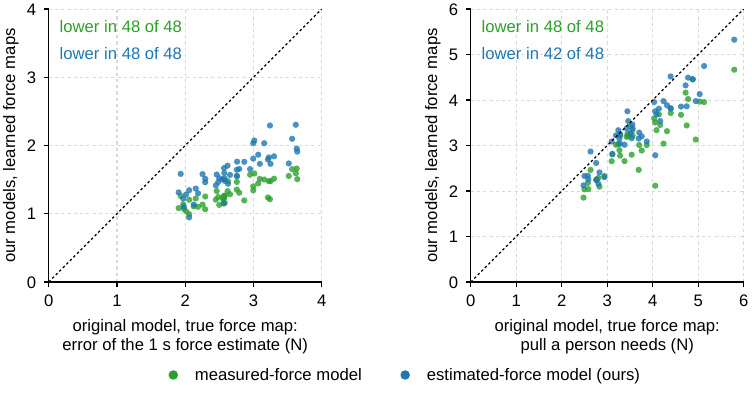}
\caption{\textbf{Learned force maps against the true force map.} Worn robot, the same 48 guidance trials, one dot per
trial. Left: error of the 1\,s mean force estimate. Right: pull. Horizontal axis: the original model with the worn
robot's true force map. Vertical axis: the measured-force and estimated-force models with their learned force maps.
First seed. Dots below the diagonal favor our models. Section~\ref{sec:shift} compares with the original model read
through the rigid-body map instead.}
\label{fig:paired}
\end{figure}

\paragraph{Force maps.}
Joint friction resists an external force, so the worn robot moves less per newton than the rigid-body map $\Gamma_b$
assumes. With $\Gamma_b$, every model recovers only 0.56 to 0.62 of the force even at step 0. The force-input models
learn the worn robot's response in $W_\phi$. Read through $\Gamma_b$, they recover 0.57 of a force and need 4.16 and
4.30\,N of pull, more than the original model (3.53\,N) and the undisturbed model with switching commands (3.83\,N).
Read through $W_\phi$, they recover 0.98 and 0.99 (seed means) and need 3.12\,$\pm$\,0.03 and 3.36\,$\pm$\,0.06\,N, less
than the original model in 45 to 47 and 39 to 41 of the 48 trials per seed. The worn robot's true force map does not
help the original model, because it also scales up the model's prediction error, and the 1\,s force error rises from
1.80 to 2.62\,N. Figure~\ref{fig:paired} compares the two trial by trial.

\paragraph{The limit of case (ii).}
Appendix~\ref{app:caseii} predicts that a change of the robot along the columns of $\Gamma_b$ enters the estimated force
as a label error. We find this error in the predicted order but with a small size. Read through the rigid-body map, the force
estimate on undisturbed walking is 1.55\,N for the original model, 1.17\,N for the estimated-force model, and 0.95 to
0.97\,N for the measured-force model and for labels from a model first adapted to the worn robot (two stages, one seed);
Table~\ref{tab:adapt} reads the fine-tuned models through $W_\phi$. Recalibration removes most of the change, so the
two-stage procedure gave no measurable gain here.

\paragraph{One model or two.}
We also considered pairing the original model for sensing with the hidden-force model for prediction. The pair would
predict nearly as well on the worn robot (0.129) and detects 90\% against 100\%, each model at its own threshold. On the test episodes, 1.3\% of the
original model's windows before a force or from 0.5\,s after it exceed its threshold, against 1.6 to 2.0\% for the
estimated-force model (three seeds). The pair has no learned map: read through $\Gamma_b$, the original model recovers
0.62 of a 20\,N hand force at the first step and the estimated-force model 0.58, whereas the latter's 0.90 in
Table~\ref{tab:adapt} is read through $W_\phi$.

\subsection{Disturbance observer}\label{sec:adapt}

\begin{table}[t]
\centering\footnotesize
\caption{\textbf{The observer as a hand-force sensor.} 20\,N hand force, same test episodes and calibration as the
world models. Gain of the estimate along the force at the first step, over the first 0.2\,s and as $\kappa$ (0.4 to
1.0\,s after onset). Estimate: its error, and its size on undisturbed walking (no force). Detected: within 0.5\,s at
1\% false alarms per 0.1\,s window. Pull: median over the 48 guidance trials. Fine-tuned models: first seed, learned
force map.}
\label{tab:adapt}
\setlength{\tabcolsep}{4pt}
\begin{tabular}{@{}lccccccc@{}}
\toprule
 & \multicolumn{3}{c}{Gain along the force} & \multicolumn{2}{c}{Estimate (N)} & & \\
\cmidrule(lr){2-4}\cmidrule(lr){5-6}
Source & first step & first 0.2\,s & $\kappa$ & error & no force & Detected & Pull (N) \\
\midrule
\multicolumn{8}{@{}l}{\emph{Nominal robot}} \\
Observer, as released & 0.01 & 0.04 & 0.58 & 9.5 & 0.9 & 6\% & 5.27 \\
Observer, no low-pass & 0.07 & 0.27 & 0.81 & 4.9 & 0.5 & 100\% & 3.91 \\
Observer, fast & 0.24 & 0.66 & 1.00 & 1.6 & 0.4 & 100\% & 2.99 \\
Original model & 0.95 & 0.97 & 0.96 & 2.5 & 0.8 & 100\% & 2.89 \\
\midrule
\multicolumn{8}{@{}l}{\emph{Worn robot}} \\
Observer, as released & 0.01 & 0.03 & 0.47 & 11.6 & 1.6 & 13\% & 6.12 \\
Observer, no low-pass & 0.06 & 0.21 & 0.77 & 6.5 & 0.9 & 100\% & 4.67 \\
Observer, fast & 0.17 & 0.44 & 0.95 & 4.2 & 0.9 & 100\% & 3.82 \\
Original model, recalibrated & 0.62 & 0.63 & 0.90 & 4.0 & 1.5 & 90\% & 3.53 \\
Measured-force model & 1.02 & 1.00 & 0.99 & 2.7 & 1.6 & 100\% & 3.09 \\
\rowcolor{ours}Estimated-force model (ours) & 0.90 & 0.77 & 1.00 & 3.3 & 2.0 & 100\% & 3.31 \\
\bottomrule
\end{tabular}
\end{table}

\paragraph{The observer as a sensor.}
Table~\ref{tab:adapt} gives the observer's sensing in all three settings. On the nominal robot it estimates a sustained
force most accurately. In the fast setting it recovers 1.00 of a sustained force with an error of 1.6\,N (original model
0.96 and 2.5\,N), but only 0.24 at the first step, where the original model recovers 0.95. Without the low-pass filter
at gain 3, it lies between the other two settings. No setting detects a 20\,N torso force (0 to 8\%),
although the fast setting estimates it. The feet push back within a few steps, and the residual sees the force minus the
ground's reaction.

\paragraph{Wear and the observer.}
The observer degrades on the worn robot, because the joints' friction and damping enter its residual next to the force.
In the fast setting its error grows 2.6 times, to 4.2\,N, and its pull rises by 0.83\,N, against 0.20 and 0.23\,N for
the force-input models read through their learned maps (Figure~\ref{fig:adapt}a). Read through $\Gamma_b$, both
force-input models need more than the observer (4.16 and 4.30 against 3.82\,N), so their lower pull than the observer's comes from the learned
map. We did not identify the observer again on the worn robot.

\begin{table}[t]
\centering\footnotesize
\caption{\textbf{Worn robot: the force given to fine-tuning.} Labels: share of the true force that the labels recover
on tug steps, and their error there. $\alpha$ (plain) and detection of a 20\,N hand force use no force map. Gain along
the force at the first step, over the first 0.2\,s and as $\kappa$, with the learned force map (first seed), and the
error of the force estimate. Pull: median over the 48 guidance trials, with the learned and with the rigid-body force
map. Ranges and $\pm$: three seeds.}
\label{tab:adaptlabels}
\setlength{\tabcolsep}{4pt}
\begin{tabular}{@{}lccccc@{}}
\toprule
 & \multicolumn{5}{c}{Force input} \\
\cmidrule(l){2-6}
 & None & & Original & Observer, & Observer, \\
 & (hidden) & Measured & model (ours) & fast & as released \\
\midrule
Seeds & 3 & 3 & 3 & 3 & 1 \\
\multicolumn{6}{@{}l}{\emph{Labels on tug steps}} \\
\quad share of the true force & --- & exact & 0.91 & 0.74 & 0.25 \\
\quad error (N) & --- & 0 & 7.4 to 7.5 & 12.5 to 12.8 & 25.3 \\
\multicolumn{6}{@{}l}{\emph{Without a force map}} \\
\quad $\alpha$ & 0.82 to 0.83 & 0.14 to 0.15 & 0.10 to 0.11 & $-$0.17 to $-$0.13 & 0.83 \\
\quad detected & 11 to 17\% & 100\% & 100\% & 100\% & 12\% \\
\multicolumn{6}{@{}l}{\emph{With the learned force map}} \\
\quad gain, first step & --- & 1.02 & 0.90 & 0.52 & 0.22 \\
\quad gain, first 0.2\,s & --- & 1.00 & 0.77 & 0.58 & 0.03 \\
\quad $\kappa$ & --- & 0.99 & 1.00 & 0.94 & 0.18 \\
\quad error (N) & --- & 2.7 to 3.5 & 3.3 to 3.9 & 4.3 to 5.2 & 23.2 \\
\multicolumn{6}{@{}l}{\emph{Pull (N)}} \\
\quad learned force map & --- & 3.12\,$\pm$\,0.03 & 3.36\,$\pm$\,0.06 & 3.45\,$\pm$\,0.04 & 9.22, 4 falls \\
\quad rigid-body force map & 7.41\,$\pm$\,0.19 & 4.16\,$\pm$\,0.09 & 4.30\,$\pm$\,0.04 & 3.73\,$\pm$\,0.08 & 7.67, 3 falls \\
\bottomrule
\end{tabular}
\end{table}

\paragraph{The observer as the force input.}
We can also take the force labels from the observer instead of the original model (Table~\ref{tab:adaptlabels}). Fine-tuned on the fast observer's estimates,
which recover 0.74 of the force and lag it by about 0.1\,s, the model keeps the sensitivity ($\alpha$ of $-$0.17 to
$-$0.13, 100\% detection, three seeds) and needs 3.45\,$\pm$\,0.04\,N of pull (Figure~\ref{fig:adapt}b), less than the
observer itself in 41 to 44 of 48 trials. The negative $\alpha$ means that these models predict slightly less motion
along a sustained hand force than the force-free dynamics. A likely cause is the labels' lag, since right after a tug ends
the label is still on. We did not test this. With the released 1\,Hz filter, the estimates hold 0.25 of the force, and
fine-tuning absorbs it as if it were hidden ($\alpha = {}$0.83, detection 12\%, one seed).

{\subsection{A real walking log}\label{app:reallog}

We ran the original model, without fine-tuning, on a public log of a real G1 that walks under the controller of
BeyondMimic~\citep{liao2026beyondmimic,liao2025beyondmimicdata}. We asked whether its prediction error is small enough on
a real robot for a pull to stand out. We use 183\,s of walking with turns at about 0.5\,m/s. The state consists of the
measured joint positions and velocities, the gyroscope and the robot's own estimate of the base pose and velocity. The
action is the commanded joint position, which this controller updates every 40\,ms, so each command covers two steps of
the model. The log reports no external forces.

\begin{table}[h]
\centering\footnotesize
\caption{\textbf{The original model on a real walking log.} Left: open-loop velocity error per component (RMSE) on the
recorded commands, 1090 windows. Right: share of trials with an alarm within 0.5\,s when we add the computed effect of a
horizontal force to the recorded error. The two values are for the two ways to split the log into calibration and test.
At 0\,N, all alarms are false.}
\label{tab:reallog}
\setlength{\tabcolsep}{4pt}
\begin{tabular}[t]{@{}lcccc@{}}
\toprule
Predictor & 20\,ms & 80\,ms & 160\,ms & 320\,ms \\
\midrule
Original model & 0.366 & 0.314 & 0.328 & 0.420 \\
MuJoCo & 0.476 & 0.342 & 0.330 & 0.434 \\
Constant velocity & 0.411 & 0.755 & 1.116 & 1.347 \\
\bottomrule
\end{tabular}\hfill
\begin{tabular}[t]{@{}lcc@{}}
\toprule
Added force & Hand & Torso \\
\midrule
0\,N & \multicolumn{2}{c}{15 / 18\%} \\
5\,N & 68 / 61\% & 16 / 17\% \\
10\,N & 100 / 100\% & 18 / 18\% \\
20\,N & 100 / 100\% & 28 / 28\% \\
40\,N & 100 / 100\% & 83 / 79\% \\
\bottomrule
\end{tabular}
\end{table}

\paragraph{Prediction.}
Over 160\,ms the original model predicts the real robot as well as MuJoCo does, and its error is 3.4 times smaller than
that of a constant velocity (Table~\ref{tab:reallog}). Over a single step it is no better than a constant velocity (0.375
against 0.367 over all 9138 steps), probably because the velocity changes little in 20\,ms compared with the measurement noise.
The one-step error is 3.9 times that in simulation without noise (0.096) and 1.5 times that with simulated sensor noise
(0.254).

\paragraph{Added forces.}
Nobody pulls the robot in this log. We therefore add the effect $\Gamma_b F$ of a force in a random horizontal direction to the
recorded one-step errors, for 0.5\,s, and apply the detector of Section~\ref{sec:setup}, with $\mu$, $\Sigma$ and the
threshold from a different part of the log. Because the robot turns, we express the errors in the frame of its base. Forces of 10\,N at the hand are detected in at least 99.7\% of the trials, and
forces of 40\,N at the torso in about 80\%. The threshold is set for 1\% false alarms per 0.1\,s window and gives 1.6 and
3.2\% on the test parts, which amounts to a false alarm in 15 to 18\% of the 0.5\,s intervals.

\paragraph{Limits.}
The added force does not move the robot. In simulation, the original model detects added and simulated forces about equally
often (torso, 20\,N, with sensor noise: 60 and 58\%), but this is not confirmed on hardware. The test also does not show
that a learned model is necessary, because the errors of the constant velocity reveal the added hand forces as well. In
simulation they do not reveal a simulated 10\,N hand force (7\% detected). The log covers one robot, one controller and
one session. We wrote down four predictions before the test. The
size of the one-step error and the rate of false alarms were as predicted. We expected the model to predict better than a
constant velocity at one step, which it does not, and fewer than 20\% detections for 20\,N at the torso, where we found
28\%. We added the open-loop test afterwards.
}

\section{Second robot}\label{app:go2w}

\paragraph{Robot, controller and world model.}
The Go2-W is a Unitree Go2 quadruped with a speed-controlled wheel at the end of each leg (12 position-controlled leg
joints, 4 wheels, 19.13\,kg), simulated in mjlab with MuJoCo Warp at a 20\,ms control step. Controller and world model come from a SuperMimic
implementation for the Go2-W~\citep{go2w_supermimic}, which builds on Go2-SuperMimic, a port of SuperMimic to the Go2;
we use its checkpoint after 40{,}000 iterations (\texttt{go2w\_terrain\_v7\_40000}).

The released controller is a blind velocity policy on the last five control steps of proprioception. The
released world model is a multilayer perceptron with three hidden layers of 512 units and SiLU activations. Its inputs
are the state (base height, gravity in the base frame, base linear and angular velocity, 12 leg joint positions and
speeds, 4 wheel speeds), the action, the previous action, the wheel frictions and center-of-mass offset, and a
$21 \times 13$ terrain height scan; it predicts the state increment and the planar pose increment, with heads for wheel
contacts and other collisions. It was trained for 40{,}000 iterations on 8-step rollouts, on mixed terrain, never
with external forces.

\paragraph{Buffers and fine-tuning.}
We drive 1024 simulated robots with the controller for 14\,s on the flat course of its evaluation environment, with its
training noise (an Ornstein--Uhlenbeck process, standard deviation 0.15, correlation 0.95 per step) and the
environment's random speed commands. Pulls start 1 to 2.5\,s after the previous one ended, last 0.2 to 1\,s, have a
size of 20 to 60\,N, and act on 23\% of the steps. Each pull has a random horizontal direction, drawn when it
starts, that turns with the robot's heading. The undisturbed buffer has the same robots without pulls.

Fine-tuning uses the world model's own loss on the state and
the pose over windows of $k = {}$8 steps inside one episode, without the contact and collision heads, for 3000 updates
of batch 2048 with Adam at a learning rate of $10^{-4}$ and gradient clipping at 1; 10\% of the robots are held out.
As on the G1, the force input adds $W_\phi(\hat s_t)\, F_t$ to the predicted velocity components. Its estimate is the original
model's force reading at every step of the buffer.

\paragraph{Tests.}
We drive 256 robots without noise, first for 6\,s without force, for calibration, and then for 30\,s with pulls of 0, 20 or
40\,N for 1\,s in a random horizontal direction, 1 to 2\,s apart. The force reading is
$\hat F_t = m\,(\Delta v_t - \mu) / \Delta t$, with $\Delta v_t$ the prediction error of the base's horizontal
velocity, $m$ the robot's mass and $\mu$ the mean on the calibration steps; $\kappa$ uses its 0.2\,s mean, 0.4 to
1.0\,s after onset. For $\alpha$, the simulator state is copied at every step and the copy steps with the same action
and no pull. The GPU contact solver is not bitwise deterministic, so a second copy steps with the pull, and the
0.3\% of steps on which it differs from the real step are left out. The prediction error is the one-step velocity RMSE
per component on the calibration steps. 10 steps after each reset are left out everywhere.

\paragraph{Time course.}
After a 40\,N pull starts, the hidden-force models recover 1.10, 0.82, 0.68, 0.61 and 0.58 in the first five
0.1\,s intervals and 0.52 at 0.9\,s; the undisturbed model stays at 1.19 to 1.22. Scaled by the original model's
1.22, the regressor of the pull from the world model's inputs predicts 1.06, 0.75, 0.60, 0.54, 0.51 and 0.47. The
three hidden-force seeds recover 0.581, 0.571 and 0.574 of a sustained pull and absorb 0.552, 0.559 and 0.556.

\section{Compute, assets and impact}\label{app:compute}

\paragraph{Compute.}
All experiments ran on one laptop with an NVIDIA GeForce RTX 5080 Laptop GPU (16\,GB) and an Intel Core Ultra 9 275HX
processor. The 71 fine-tuning runs on the G1 whose summaries we saved took 12.5 hours in total, with a median of 10
minutes and at most 54 minutes per run. These times include the collection of the buffer when a run collected its
own, which takes less than a minute. The tests and preliminary runs are not included. The G1 code uses Python 3.11, PyTorch 2.14, MuJoCo 3.16, MuJoCo Warp 3.8 and mjlab 1.2, and the Go2-W code uses Python 3.12, PyTorch 2.15, MuJoCo 3.11, MuJoCo Warp 3.11 and mjlab 1.6.

\paragraph{Assets and licenses.}
The SuperMimic reproduction~\citep{supermimic_mjlab} with its world-model checkpoint, mjlab~\citep{zakka2026mjlab},
MuJoCo~\citep{todorov2012mujoco} and MuJoCo Warp are released under the Apache-2.0 license. The Go2-W
implementation~\citep{go2w_supermimic} and Go2-SuperMimic, on which it builds, are under the MIT license.
The real walking log~\citep{liao2025beyondmimicdata} is released under the CC-BY 4.0 license.
ADAPT's public code~\citep{lyu2026adapt} states no license. We run its observer unchanged and do not redistribute it.

\paragraph{Broader impact.}
Robots that work near people rely on sensing contact forces. We show that fine-tuning a world model on operation logs can remove this sensing while the prediction error improves, and we give a test and a remedy. We think both
make force sensing with learned models safer to use, and we see no direct path from this work to a harmful
application. A force estimate from a learned model does not replace a certified safety sensor, and all forces in
our tests are simulated.

\section{Comparison with prior work}\label{app:related}

Table~\ref{tab:related} compares this paper with the lines of prior work discussed in Section~\ref{sec:related}.

\begin{table}[h]
\centering\small
\caption{\textbf{Prior work and this paper.} Learned: learned dynamics model. Senses: estimates or detects external
forces. No sensor: trains without measured forces. Adapts: updated with the changed robot's data. Unrecorded: learns
force-free dynamics from data with unmeasured forces. \checkmark\ yes, $\circ$ partly, $\times$ no or not addressed,
--- not applicable. $^a$Where the original model senses the force (G1 hand, Go2-W body), given a force map there and
undisturbed episodes for calibration.}
\label{tab:related}
\setlength{\tabcolsep}{5pt}
\begin{tabular}{@{}lccccc@{}}
\toprule
 & Learned & Senses & No sensor & Adapts & Unrecorded \\
\midrule
Rigid-body estimators \citep{deluca2006collision,haddadin2017collisions,lyu2026adapt,pudasaini2026fame} & $\times$ & \checkmark & \checkmark & $\times$ & --- \\
Learned estimators \citep{lim2023proprioceptive} & \checkmark & \checkmark & $\circ$ & $\times$ & $\times$ \\
World-model error as a sensor \citep{klintefors2026temporal,domberg2025anomaly} & \checkmark & \checkmark & \checkmark & $\times$ & $\times$ \\
Self-adapting models \citep{domberg2026selfadapting} & \checkmark & $\times$ & --- & \checkmark & $\times$ \\
Parameter identification \citep{chen2026wmsysid} & \checkmark & $\times$ & --- & \checkmark & $\times$ \\
Closed-loop identification \citep{forssell1999closed,kon2022closed} & $\circ$ & $\times$ & --- & \checkmark & \checkmark \\
Deconfounded RL \citep{rezende2020causally,venkatesh2025confounding} & \checkmark & $\times$ & --- & --- & $\circ$ \\
\midrule
\rowcolor{ours}Ours & \checkmark & \checkmark & \checkmark$^a$ & \checkmark & \checkmark \\
\bottomrule
\end{tabular}
\end{table}

\end{document}